\documentclass[]{onethree}

\usepackage[toc,page,header]{appendix}
\usepackage{minitoc}
\usepackage{bm}
\usepackage{wrapfig}
\usepackage{enumitem}

\usepackage[numbers]{natbib}
\usepackage{amsmath,amssymb,amsfonts}
\usepackage{algorithmic,algorithm}
\usepackage{hyperref}
\usepackage{microtype}
\usepackage{booktabs}
\usepackage{multicol}
\usepackage{multirow}
\usepackage{array}
\usepackage{graphicx}
\usepackage{url}

\usepackage{mathtools}
\usepackage{amsthm}

\usepackage{graphicx}
\usepackage{booktabs} 
\usepackage{caption}
\usepackage{verbatim}
\usepackage{threeparttable}
\usepackage[table]{xcolor}
\definecolor{first}{RGB}{191, 225, 201} 
\definecolor{second}{RGB}{227, 237, 185} 
\definecolor{third}{RGB}{254, 250, 194} 
\newcommand{\cI}{\cellcolor{first}}
\newcommand{\cII}{\cellcolor{second}}
\newcommand{\cIII}{\cellcolor{third}}

\title{One Lesion, Many Views: Disentangled Vision-Language Pretraining for Multi-Dimensional Lesion Understanding}

\author[1,2]{Yifei Sun}
\author[2]{Haibo Jin}
\author[2]{Yuan Gao}
\author[2]{Wei Liu}
\author[2]{Yi Huang}
\author[2,3]{Hao Zhang}
\author[2,4]{Kaihua Hou}
\author[1]{Jian Wu}
\author[1,\dagger]{Hongxia Xu}
\author[2]{Ling Zhang}
\author[5]{Yu Shi}
\author[2,\dagger]{Ke Yan}

\affiliation[1]{Zhejiang University}
\affiliation[2]{DAMO Academy, Alibaba Group}
\affiliation[3]{Fudan University}
\affiliation[4]{University of California, Berkeley}
\affiliation[5]{Shengjing Hospital of China Medical University}

\contribution[\dagger]{Corresponding authors}

\abstract{
Vision-Language Pretraining (VLP) has emerged as a powerful paradigm for medical image understanding by leveraging unstructured reports. However, existing medical VLP methods often fall short in fine-grained lesion understanding, primarily due to the inherent sparsity of lesion-specific information within free-text reports and the lack of explicit lesion-level anchoring during alignment. To address these limitations, we propose Lesion-CLIP, a disentangled VLP framework for multi-dimensional lesion understanding, organizing the lesion-centric VLP along three axes: (1) what to align, via multi-dimensional data decoupling that decomposes 3D CT scans and radiology reports into five distinct semantic dimensions; (2) where to align, through dimension-specific space decoupling which projects image features into distinct subspaces; (3) how to align, using asymmetric direction decoupling to perform hierarchical dimension-level and lesion-level alignment. To support this framework, we curate LiLA, a pathology-calibrated 3D CT lesion dataset spanning type, size, location, phase, and attribute. Extensive experiments on LiLA and the public MSWAL dataset demonstrate that Lesion-CLIP achieves state-of-the-art performance across both discriminative and generative tasks.
\vspace{-0.1cm}
}

\checkdata[Email]{
  \href{mailto:diaoquesang@gmail.com}{diaoquesang@gmail.com}\hspace{2em}
}

\begin{document}
\maketitle





\section{Introduction}

Vision-Language Pretraining (VLP) has emerged as a cornerstone of medical image understanding by leveraging unstructured reports to learn transferable multimodal representations. This paradigm has evolved rapidly along two main trajectories: spatial dimensionality and semantic granularity. To capture the volumetric context beyond early 2D models \citep{zhang2022contrastive, wang2022medclip}, recent advancements have transitioned to 3D VLP, training volumetric foundation models on large-scale CT data \citep{hamamci2026generalist, blankemeier2026merlin}. Concurrently, medical VLP has progressed from coarse, scan-level matching \citep{lin2023pmc, zhang2025multimodal} to fine-grained, anatomy-level grounding \citep{shui2025largescale, cao2025boosting}. By segmenting scans into predefined anatomical structures and pairing them with localized report descriptions, these frameworks have effectively mitigated the spatial ambiguity inherent in global matching. This continuous drive toward spatial and semantic localization presents an unprecedented opportunity to transition from whole-scan screening to fine-grained, lesion-focused medical image understanding.

\begin{figure*}[t]
    \centering
    \includegraphics[width=0.9\linewidth]{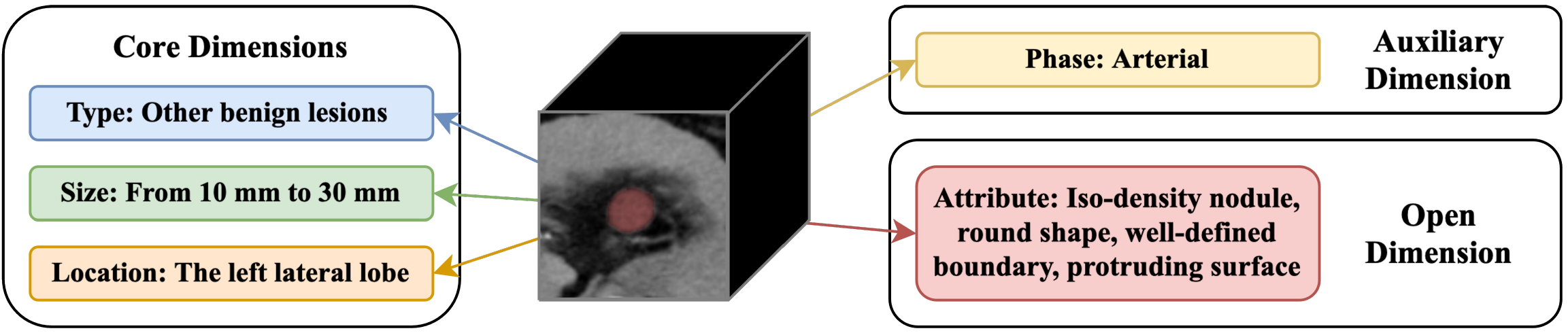}
    \caption{Schematic of the multi-dimensional nature of lesions.}
    \label{dim_pdf}
\end{figure*}

Despite these advancements, existing medical VLP methods face a critical bottleneck when applied to fine-grained lesion understanding, constrained by a dual dilemma of methodological entanglement and benchmark scarcity. Specifically, current models fail to capture localized pathologies due to the inherent sparsity of lesion-specific information within free-text reports and the lack of explicit lesion-level anchoring during alignment. In clinical practice, evaluating a lesion is essentially multi-dimensional~\citep{ganeshan2018structured, nobel2022structured}, requiring the simultaneous assessment of its diagnostic type, physical size, anatomical location, imaging phase, and phenotypic attribute, as illustrated in Fig.~\ref{dim_pdf}. Existing global or anatomy-aligned VLP methods compress these heterogeneous and sparse semantic dimensions into a single embedding space for holistic alignment, causing severe representation interference. Resource-wise, existing lesion-level benchmarks are highly fragmented. As illustrated in Appendix~\ref{app_dc}, they either restrict annotations to 2D slices \citep{zhu2026ct} or provide 3D masks without unstructured text narratives \citep{wu2025mswal}, leaving a critical void of a high-quality, multi-dimensional 3D lesion dataset for fine-grained training and evaluation.

To bridge this gap, we propose Lesion-CLIP, a disentangled VLP framework for multi-dimensional lesion understanding. Unlike prior approaches that rely primarily on holistic alignment, our method explicitly reformulates the lesion-centric VLP along three axes: (1) \textit{what} to align, via multi-dimensional data decoupling that decomposes 3D CT scans and radiology reports into five distinct semantic dimensions; (2) \textit{where} to align, through dimension-specific space decoupling which projects image features into distinct subspaces; (3) \textit{how} to align, using asymmetric direction decoupling to perform hierarchical dimension-level and lesion-level alignment. To support this framework, we curate LiLA, a pathology-calibrated 3D CT lesion dataset spanning type, size, location, phase, and attribute. Extensive experiments on LiLA and the public MSWAL dataset demonstrate that Lesion-CLIP achieves state-of-the-art performance across both discriminative and generative tasks. Notably, zero-shot Lesion-CLIP consistently outperforms established fully supervised models across all core dimensions on LiLA, achieving an absolute improvement of 7.56\% in lesion classification accuracy. Our contributions can be summarized as follows:
\begin{itemize}
\item We propose Lesion-CLIP, a disentangled VLP framework for multi-dimensional lesion understanding, which shifts the medical VLP focus from holistic anatomical matching to decoupled lesion analysis. 
\item We formulate \textit{what}, \textit{where}, and \textit{how} to align by introducing multi-dimensional data decoupling, dimension-specific space decoupling, and asymmetric direction decoupling.
\item We curate LiLA, a pathology-calibrated multi-dimensional 3D CT lesion dataset providing rich, localized cross-modal supervision.
\item Extensive experiments on LiLA and the public MSWAL dataset demonstrate that Lesion-CLIP achieves state-of-the-art performance across both discriminative and generative tasks.
\end{itemize}
\section{Related Work}

\subsection{Medical Vision-Language Pretraining}

Early medical VLP frameworks primarily focused on 2D images, notably chest radiographs or those sourced from general biomedical literature. For instance, ConVIRT~\citep{zhang2022contrastive} pioneered bidirectional contrastive learning between X-ray images and clinical reports, laying the foundation for subsequent large-scale 2D models like BiomedCLIP~\citep{zhang2025multimodal}.  However, these 2D models cannot capture the volumetric context inherent in 3D medical scans~\citep{shui2025largescale}. Therefore, recent advancements have transitioned from 2D to 3D VLP. RadCLIP~\citep{lu2025radclip} incorporates a slice-pooling mechanism to analyze volumetric radiology data, while CT-CLIP~\citep{hamamci2026generalist} aligns 3D CT volumes with text reports to enable zero-shot multi-abnormality detection. Furthermore, Merlin~\citep{blankemeier2026merlin} represents a 3D foundation model trained on millions of CT scans with comprehensive electronic health records and radiology reports. Despite their success, these models align whole 3D volumes with reports globally, falling short in capturing localized features.

To overcome the limitations of global image-text matching, medical VLP has evolved from coarse-grained to fine-grained alignment. Early coarse-grained methods, such as MedCLIP~\citep{wang2022medclip} and PMC-CLIP~\citep{lin2023pmc}, rely on global representation matching between entire images and text reports. To model localized semantics, implicit fine-grained models like GLoRIA~\citep{huang2021gloria} and MGCA~\citep{wang2022multi} leverage a cross-attention mechanism to capture correspondences between regions and words. Moving beyond these approaches, explicit fine-grained methods have been proposed to anchor medical concepts to explicit regions. For example, fVLM~\citep{shui2025largescale} explicitly segments CT scans into predefined anatomical regions produced by TotalSegmentator~\citep{wasserthal2023totalsegmentator} and pairs them with corresponding sentences in radiology reports. Building upon this organ-aware paradigm, ViSD-Boost~\citep{cao2025boosting} further enhances the visual semantic density of these anatomical regions by incorporating disease-level contrastive learning and anatomical normality modeling. However, these methods focus primarily on anatomy-level alignment, largely overlooking the localized nature of individual lesions. In contrast, our proposed Lesion-CLIP achieves fine-grained lesion-level anchoring.

\subsection{Multi-Dimensional Lesion Understanding}

Multi-dimensional lesion analysis requires highly detailed and annotated datasets. Early efforts mainly focused on harvesting structured datasets. For instance, DeepLesion~\citep{yan2018deeplesion} mined thousands of universal lesion annotations from Picture Archiving and Communication System (PACS) bookmarks, capturing bounding boxes and physical measurements for lesion analysis in 2D CT slices. Building upon this resource, subsequent studies further enriched lesion-level supervision with report-derived semantic labels. LesaNet~\citep{yan2019holistic} leveraged a 171-tag ontology mined from radiology reports, covering body parts, lesion types, and attributes, while MULAN~\citep{yan2019mulan} incorporated 185 report-derived tags for comprehensive lesion characterization. These efforts demonstrated the value of enriching localized lesion annotations with structured semantic information. In parallel, research also progressed from 2D key slices to 3D volumetric datasets to better capture the spatial complexity of lesions. KiTS~\citep{heller2021state} and LiTS~\citep{bilic2023liver} provided voxel-level 3D annotations for specific organs and tumors. Subsequently, MSWAL~\citep{wu2025mswal} scaled this effort to the entire abdominal cavity, curating a multi-organ lesion dataset to capture a broader spectrum of clinical pathologies. However, these lesion datasets lack unstructured, natural language narratives, such as attribute descriptions, which are crucial for providing rich diagnostic context. Consequently, recent benchmarks have transitioned towards integrating structured annotations with unstructured text. A notable milestone is CT-Bench~\citep{zhu2026ct}, which extends DeepLesion by pairing over 20,000 CT lesion annotations with both structured physical measurements and unstructured text descriptions. Despite these advances, there is a critical lack of a multi-dimensional 3D benchmark that integrates localized lesions with both structured and unstructured annotations. To bridge this gap, we curate LiLA, a pathology-calibrated 3D CT lesion dataset spanning type, size, location, phase, and attribute, providing a dedicated foundation for training and evaluating multi-dimensional lesion understanding.
\section{Method}

\begin{figure*}[t]
    \centering
    \includegraphics[width=0.9\linewidth]{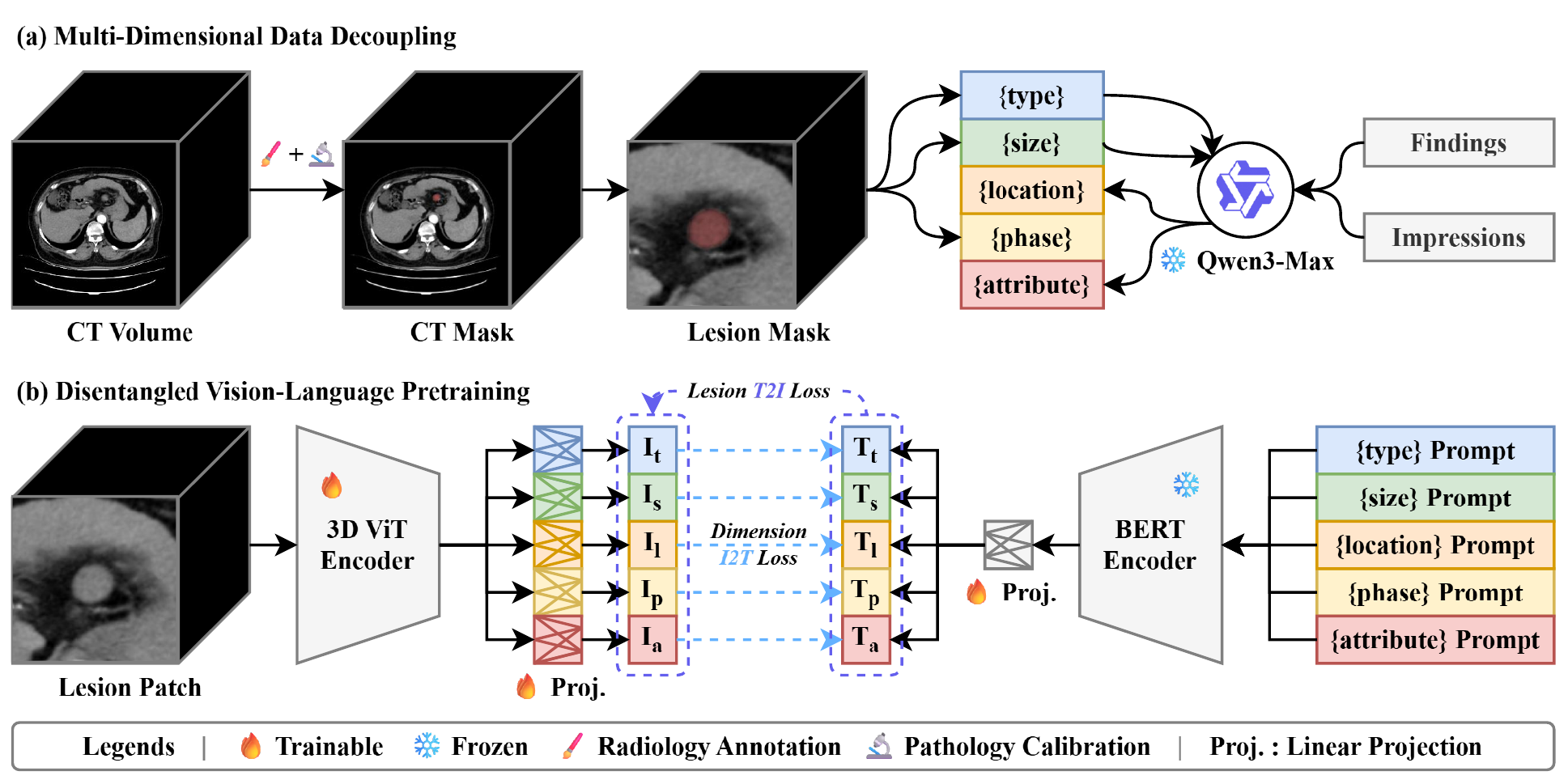}
    \caption{Overview of the proposed Lesion-CLIP. (a) Multi-dimensional data decoupling: 3D CT scans and radiology reports are decomposed into five semantic dimensions. (b) Disentangled VLP: Image features are projected into distinct subspaces for hierarchical dimension-level Image-to-Text (I2T) and lesion-level Text-to-Image (T2I) alignment with text representations.}
    \label{frame1}
\end{figure*}

In this section, we present Lesion-CLIP, a disentangled VLP framework for multi-dimensional lesion understanding. As illustrated in Fig.~\ref{frame1}, Lesion-CLIP relies on three core mechanisms: multi-dimensional data decoupling (Sec.~\ref{mddd}), dimension-specific space decoupling (Sec.~\ref{dssd}), and asymmetric direction decoupling (Sec.~\ref{add}).

\subsection{Multi-Dimensional Data Decoupling}
\label{mddd}

Targeting the semantic sparsity in free-text radiology reports manifested primarily in missing contexts, descriptive irregularities, and diagnostic speculation, we first establish \textit{what} to align by decomposing the raw data into five distinct semantic dimensions: type, size, location, phase, and attribute. Unlike prior works that rely solely on noisy report parsing~\citep{shui2025largescale, cao2025boosting}, our decoupling pipeline leverages multi-source clinical and physical priors to construct high-fidelity supervision signals while providing reliable anchors for subsequent text grounding.

\textbf{Radiology Annotation and Pathology Calibration.} 
The foundation of our data decoupling lies in systematic clinical annotation and calibration. For each case, a radiologist independently drafts the findings and impressions based on the original CT scan. Subsequently, a second radiologist manually annotates the 3D lesion mask on the venous phase volume, with access to the written report to facilitate precise spatial localization. The mask is then propagated to the remaining phases via 3D deformable registration~\citep{mok2024modality}. This sequential, report-informed annotation protocol ensures spatial consistency between the visual mask and the text narrative while preserving the independence of the original diagnostic interpretation. Crucially, the lesion type is not derived from noisy radiology reports but is calibrated against histopathological examination results to establish a reliable clinical reference standard. Specifically, this calibration is applied to suspected malignant lesions with histopathological confirmation, whereas typical benign lesions are verified based on established radiological criteria. This guarantees that the primary classification signal is free from the hallucination or ambiguity often present in uncalibrated imaging-only labels.

\textbf{Physical Measurement and Patch-Level Extraction.}
To avoid the inconsistency of free-form natural language size descriptions, we derive physical measurements directly from the masks and discretize them into ordinal bins to define the size dimension. Subsequently, we resample each volume to an isotropic resolution of 1 mm and perform cropping to extract $96 \times 96 \times 96$ voxel patches, each centered at the geometric center of the lesion isolated via connected component analysis, enabling precise visual anchoring. Additionally, the imaging phase of each patch is extracted automatically from the metadata, providing essential temporal context for contrast-enhanced studies.

\textbf{LLM-Driven Text Grounding.}
To ground the anatomical location and phenotypic attribute in radiology reports while maintaining alignment with the visual evidence, we employ a Large Language Model (LLM), Qwen3-Max~\citep{yang2025qwen3}, as an information extractor rather than a generator. Conditioned on the pathology-calibrated type, measured size, and metadata-derived phase, the LLM localizes the target lesion within the radiologist's findings, using the impressions only as auxiliary context. It then extracts the anatomical location mapped to a fixed vocabulary and the phenotypic attribute description strictly from the text span describing the matched lesion. This grounding strategy promotes spatial and semantic consistency between the extracted text descriptions and the cropped lesion patches, effectively distilling dense supervision from sparse narratives. All extracted results are reviewed by a radiologist, with identified errors manually corrected. Notably, the initial LLM grounding error rate is below 1\%. The detailed prompt design is provided in Appendix~\ref{app_pdtg}.

\subsection{Dimension-Specific Space Decoupling}
\label{dssd}

Having established five distinct semantic dimensions, we next address \textit{where} to align. Projecting heterogeneous concepts into a single shared embedding space can cause representation interference. To mitigate this, we introduce dimension-specific space decoupling, which learns dedicated visual subspaces for each dimension while maintaining a unified text representation space for semantic coherence. While the text inputs are already decoupled by dimension, the image features remain highly entangled, requiring separate visual projections to isolate distinct semantics. 

Formally, let $f_v(\cdot)$ and $f_t(\cdot)$ denote the 3D vision encoder and the frozen text encoder, with output feature sizes of $D_v$ and $D_t$, respectively. For each semantic dimension $m \in \{1, \dots, M\}$, we learn a dedicated visual projection matrix $\mathbf{W}_v^m \in \mathbb{R}^{D \times D_v}$ to map the global image features $f_v(I)$ into a dimension-specific subspace in $\mathbb{R}^D$. Conversely, a shared text projection $\mathbf{W}_t \in \mathbb{R}^{D \times D_t}$ is applied across all dimensions to project the text features $f_t(T^m)$ into the same joint embedding space in $\mathbb{R}^D$, thereby preserving the inter-dimensional semantic relationships inherent in natural language. The normalized embeddings for the $m$-th dimension are computed as follows:
\begin{equation}
\label{eq:projection}
\mathbf{z}_v^m = \frac{\mathbf{W}_v^m \, f_v(I)}{\|\mathbf{W}_v^m \, f_v(I)\|_2}, \quad
\mathbf{z}_t^m = \frac{\mathbf{W}_t \, f_t(T^m)}{\|\mathbf{W}_t \, f_t(T^m)\|_2},
\end{equation}
where $I$ denotes the input lesion patch and $T^m$ represents the text prompt templated for dimension $m$, as detailed in Appendix~\ref{app_ptvlp}. This decoupling design fosters structural separation among the visual subspaces, allowing the model to capture dimension-specific semantics.

\subsection{Asymmetric Direction Decoupling}
\label{add}

Finally, we optimize \textit{how} to align by acknowledging the intrinsic asymmetry between visual perception and linguistic description. Image features of a lesion are holistic and multi-dimensional, whereas text descriptions are typically sequential and dimension-specific. Therefore, we propose asymmetric direction decoupling, which applies distinct alignment strategies for Image-to-Text (I2T) and Text-to-Image (T2I) directions.

Specifically, the I2T direction is conceptualized as a dense-to-sparse analytical process. Due to the highly dense and redundant volumetric details within a 3D CT lesion patch, mapping this visual signal into the decoupled semantic subspaces $\mathbf{z}_v^m$ serves as an effective divide-and-conquer strategy to mitigate cross-dimensional representation interference. Conversely, the T2I direction is modeled as a sparse-to-dense integrative process. To impose a global cohesive constraint over the decoupled subspaces, we treat the lesion as a unified entity with clinically correlated semantic dimensions, leveraging lesion-level alignment of the integrated representations to capture their joint distribution.

\textbf{Dimension-Level I2T Alignment.}
To leverage the fine-grained nature of space decoupling, the I2T direction enforces alignment exclusively within each distinct subspace. This objective encourages the dimension-specific visual projector $\mathbf{W}_v^m$ to isolate features dedicated solely to its corresponding semantic dimension. For a training batch of size $B$, let $\mathbf{z}_{v,i}^{m}$ and $\mathbf{z}_{t,i}^{m}$ denote the normalized visual and text embeddings of the $i$-th instance for dimension $m$. The dimension-level I2T contrastive loss for dimension $m$ is formulated as follows:
\begin{equation}
\ell^m_{\text{I2T}} = -\frac{1}{B} \sum_{i=1}^{B} \log \frac{\exp\left(\tau_m \langle \mathbf{z}_{v,i}^{m}, \mathbf{z}_{t,i}^{m} \rangle\right)}{\sum_{j=1}^{B} \exp\left(\tau_m \langle \mathbf{z}_{v,i}^{m}, \mathbf{z}^{m}_{t,j} \rangle\right)},
\label{eq:i2t_loss}
\end{equation}
where $\tau_m = \exp(\theta_m)$ is a learnable logit scale parameter for dimension $m$, conceptually acting as the inverse temperature. This dimension-specific optimization mitigates the risk of dominant dimensions overshadowing subtler ones.

\textbf{Lesion-Level T2I Alignment.}
In the T2I direction, we perform lesion-level alignment between the integrated representations of both modalities. Beyond capturing cross-dimensional correlations, this global constraint serves as a gravitational anchor to regularize the shared 3D vision encoder $f_v(\cdot)$. While the independent I2T losses pull the shared visual backbone in divergent gradient directions, the global T2I loss ensures that their integrated visual representation remains structurally bound to the same physical lesion, thereby mitigating potential subspace drift.

Formally, the integrated representations $\bar{\mathbf{z}}_{v,i}$ and $\bar{\mathbf{z}}_{t,i}$ for the $i$-th instance are derived via average pooling followed by $\ell_2$ normalization across all $M$ dimensions:
\begin{equation}
\bar{\mathbf{z}}_{v,i} = \frac{\sum_{m=1}^{M} \mathbf{z}_{v,i}^{m}}{\left\| \sum_{m=1}^{M} \mathbf{z}_{v,i}^{m} \right\|_2}, \quad \bar{\mathbf{z}}_{t,i} = \frac{\sum_{m=1}^{M} \mathbf{z}_{t,i}^{m}}{\left\| \sum_{m=1}^{M} \mathbf{z}_{t,i}^{m} \right\|_2}.
\label{eq:integrated_embeddings}
\end{equation}
Using the geometric mean of dimension-specific logit scales, where each scale is parameterized as $\tau_m = \exp(\theta_m)$, we derive the global inverse temperature $\tau_h$ as:
\begin{equation}
\tau_h = \left( \prod_{m=1}^{M} \tau_m \right)^{1/M} = \exp \left( \frac{1}{M} \sum_{m=1}^M \theta_m \right),
\label{eq:tau_h}
\end{equation}
which simplifies to the exponential of the arithmetic mean of the learnable log scale parameters $\theta_m$. The lesion-level T2I contrastive loss is then defined as follows:
\begin{equation}
\ell^h_{\text{T2I}} = -\frac{1}{B} \sum_{i=1}^{B} \log \frac{\exp\left(\tau_h \langle \bar{\mathbf{z}}_{v,i}, \bar{\mathbf{z}}_{t,i} \rangle\right)}{\sum_{j=1}^{B} \exp\left(\tau_h \langle \bar{\mathbf{z}}_{v,j}, \bar{\mathbf{z}}_{t,i} \rangle\right)}.
\label{eq:t2i_loss}
\end{equation}

\textbf{Total Pretraining Objective.}
The final VLP objective is given by the following equation:
\begin{equation}
\mathcal{L}_{\text{VLP}} = \frac{1}{M + 1} \left( \sum_{m=1}^{M} \ell^m_{\text{I2T}} + \ell^h_{\text{T2I}} \right).
\label{eq:total_vlp_loss}
\end{equation}
This hierarchical formulation harmonizes dense-to-sparse analysis with sparse-to-dense integration.
\section{Experiments and Discussion}

\subsection{Experimental Setup}
\label{es}

\textbf{Datasets.}
To evaluate the efficacy of multi-dimensional lesion understanding, we conduct experiments on two complementary 3D CT lesion datasets: \textbf{LiLA}, our curated dataset providing fine-grained, pathology-calibrated information across five dimensions for in-depth analysis, and \textbf{MSWAL} \citep{wu2025mswal}, a large-scale public multi-organ lesion dataset used to assess the model's robustness and generalization across diverse clinical scenarios. Detailed dataset comparison and statistics for LiLA and MSWAL are provided in Appendix~\ref{app_dc} and Appendix~\ref{app_ds}.

\textbf{LiLA} is an in-house pathology-calibrated 3D CT lesion dataset curated for multi-dimensional lesion understanding, which contains 6,136 scans and 30,134 liver lesions spanning 11 distinct lesion types. Each lesion is paired with a 3D mask and multi-dimensional information including its type, size, location, phase, and attribute. The lesions are divided into training, validation, and test sets at an 8:1:1 ratio at the patient level.

\textbf{MSWAL} is a public 3D whole-abdominal CT lesion dataset initially constructed for lesion segmentation, which contains 694 scans. In this work, we extracted 3,424 lesions from the 484 publicly available scans. Each lesion is paired with a 3D mask and its corresponding type label. The lesions are divided into training, validation, and test sets at an 8:1:1 ratio at the patient level.

\textbf{Evaluation Metrics.} 
For discriminative tasks, we employ Accuracy (ACC), macro-averaged Area Under the ROC Curve (AUC), and Mean Absolute Error (MAE) specifically for the ordinal size dimension. For generative tasks, we evaluate performance using the clinical semantic metric GREEN \citep{ostmeier2024green}, alongside standard lexical metrics including BLEU-1/2/3/4 \citep{papineni2002bleu} and ROUGE-L \citep{lin2004rouge}. Furthermore, computational cost is assessed by Parameter Counts (Params), Floating-Point Operations (FLOPs), and Video Random Access Memory (VRAM).

\textbf{Implementation Details.} 
Implementation details are available in Appendix~\ref{app_id}.

\begin{table*}[!t]
\setlength{\tabcolsep}{4pt}
\renewcommand{\arraystretch}{0.9}
\caption{Comparison of zero-shot Lesion-CLIP with fully supervised models for multi-dimensional lesion understanding on the LiLA dataset, where all fully supervised models are jointly trained with three task-specific heads. Best results are highlighted as \colorbox{first}{\textbf{first}}, \colorbox{second}{second}, and \colorbox{third}{third}.}
\label{table_comp_in_sup}
\centering
\fontsize{9.5pt}{11pt}\selectfont
\begin{tabular}{ccccccc}
\toprule
\multirow{2.4}{*}{Method} & \multicolumn{2}{c}{Type} & \multicolumn{2}{c}{Size} & \multicolumn{2}{c}{Location} \\
\cmidrule{2-7}
& ACC (\%) & AUC (\%) & ACC (\%) & MAE & ACC (\%) & AUC (\%) \\
\midrule
3D ResNet-50 & 53.13 & \cIII{80.97} & 61.38 & \cIII{0.44} & 70.39 & 74.50\\
3D DenseNet-121 & 52.24 & 79.93 & 54.65 & 0.52 & \cIII{71.18} & 75.59\\
CT-ViT & 54.65 & 78.70 & \cIII{62.17} & 0.49 & \cII{72.24} & 75.37\\
\midrule
\textbf{Lesion-CLIP} & \cI{\textbf{62.21}} & \cI{\textbf{84.35}} & \cI{\textbf{67.64}} & \cI{\textbf{0.39}} & \cI{\textbf{72.84}} & \cI{\textbf{80.34}}\\
\textit{w/o Attribute} & \cII{57.60} & \cII{81.31} & \cII{64.52} & \cII{0.43} & 68.67 & \cIII{75.94}\\
\textit{w/o Phase} & \cIII{55.22} & 80.23 & 61.68 & 0.47 & 70.69 & \cII{76.10}\\
\textit{w/o Both} & 54.95 & 79.22 & 60.62 & 0.49 & 68.60 & 75.54\\
\bottomrule
\end{tabular}
\footnotesize
\end{table*}

\begin{table*}[!t]
\setlength{\tabcolsep}{4pt}
\renewcommand{\arraystretch}{0.9}
\caption{Comparison of different methods for lesion classification under linear probing settings with varying labeled data ratios on the LiLA dataset. Best results are highlighted as \colorbox{first}{\textbf{first}}, \colorbox{second}{second}, and \colorbox{third}{third}.}
\label{table_comp_in_lp}
\centering
\fontsize{9.5pt}{11pt}\selectfont
\begin{tabular}{cccccccc}
\toprule
\multirow{2.4}{*}{Method} & \multirow{2.4}{*}{Source} & \multicolumn{2}{c}{1\% Data} & \multicolumn{2}{c}{10\% Data} & \multicolumn{2}{c}{100\% Data} \\
\cmidrule{3-8}
& & ACC (\%) & AUC (\%) & ACC (\%) & AUC (\%) & ACC (\%) & AUC (\%) \\
\midrule
Radiomics & Cancer Res.$_{17}$ & \cII{44.39} & \cII{70.43} & \cII{50.55} & \cII{75.12} & \cII{54.95} & \cII{79.38}\\
\midrule
CLIP & ICML$_{21}$ & 30.31 & \cIII{62.14} & 35.01 & 69.55 & 39.65 & 74.53\\
BiomedCLIP & NEJM AI$_{25}$ & 27.92 & 59.83 & 34.15 & 69.37 & 35.91 & 70.14\\
fVLM & ICLR$_{25}$ & 30.47 & 54.27 & 33.42 & 65.57 & 36.63 & 68.70\\
RadCLIP & TNNLS$_{25}$ & 30.44 & 61.73 & 36.47 & 68.64 & 41.47 & 73.52\\
ViSD-Boost & ICCV$_{25}$ & \cIII{30.71} & 61.46 & 32.06 & 64.11 & 32.36 & 66.61\\
CT-CLIP & Nature BME$_{26}$ & 27.96 & 55.77 & 32.03 & 64.08 & 34.68 & 67.51\\
Merlin & Nature$_{26}$ & 30.08 & 58.09 & \cIII{41.27} & \cIII{70.87} & \cIII{44.92} & \cIII{74.91}\\
\midrule
\textbf{Lesion-CLIP} & \textbf{Ours} & \cI{\textbf{62.54}} & \cI{\textbf{83.90}} & \cI{\textbf{63.86}} & \cI{\textbf{84.69}} & \cI{\textbf{64.16}} & \cI{\textbf{85.11}}\\
\bottomrule
\end{tabular}
\end{table*}

\subsection{Discriminative Evaluation}

We evaluate the discriminative capability of Lesion-CLIP across zero-shot and linear probing settings to assess both its representation quality and downstream transferability.

\textbf{Zero-Shot Multi-Dimensional Lesion Understanding.} 
Table~\ref{table_comp_in_sup} compares zero-shot Lesion-CLIP with fully supervised models on the LiLA dataset. Notably, Lesion-CLIP outperforms 3D ResNet-50~\citep{he2016deep}, 3D DenseNet-121~\citep{huang2017densely}, and CT-ViT~\citep{hamamci2024generatect} across all three core dimensions. Specifically, it achieves 62.21\% accuracy and 84.35\% AUC on the primary type dimension. For ordinal size grading, it yields the lowest MAE of 0.39. In terms of anatomical location, it establishes a leading accuracy of 72.84\% and an AUC of 80.34\%. Furthermore, the dimension ablation results demonstrate that removing either attribute or phase supervision degrades performance, suggesting that Lesion-CLIP effectively leverages auxiliary phase cues and open attribute semantics for lesion understanding. Extended analyses in Appendices~\ref{app_cfsm},~\ref{app_ppp},~\ref{app_pcp}, and~\ref{app_cs} present category-wise comparisons, per-phase performance profiles, per-class breakdowns, and representative case studies, respectively.

\begin{table*}[!t]
\setlength{\tabcolsep}{4pt}
\renewcommand{\arraystretch}{0.9}
\caption{Comparison of different methods for lesion classification under linear probing settings with varying labeled data ratios on the MSWAL dataset. Best results are highlighted as \colorbox{first}{\textbf{first}}, \colorbox{second}{second}, and \colorbox{third}{third}.}
\label{table_comp_ex}
\centering
\fontsize{9.5pt}{11pt}\selectfont
\begin{tabular}{cccccccc}
\toprule
\multirow{2.4}{*}{Method} & \multirow{2.4}{*}{Source} & \multicolumn{2}{c}{1\% Data} & \multicolumn{2}{c}{10\% Data} & \multicolumn{2}{c}{100\% Data} \\
\cmidrule{3-8}
& & ACC (\%) & AUC (\%) & ACC (\%) & AUC (\%) & ACC (\%) & AUC (\%) \\
\midrule
Radiomics & Cancer Res.$_{17}$ & 43.16 & \cII{66.07} & \cII{54.71} & 75.01 & 65.65 & 88.70\\
\midrule
CLIP & ICML$_{21}$ & \cII{49.85} & 64.46 & 51.67 & \cII{78.65} & 61.40 & 86.16\\
BiomedCLIP & NEJM AI$_{25}$ & 44.38 & \cIII{66.03} & 45.59 & 76.97 & 63.53 & \cIII{89.84}\\
fVLM & ICLR$_{25}$ & \cIII{47.11} & 62.59 & \cIII{54.41} & \cIII{78.29} & \cIII{67.48} & 89.32\\
RadCLIP & TNNLS$_{25}$ & 43.77 & 53.61 & 52.89 & 66.47 & 60.49 & 80.77\\
ViSD-Boost & ICCV$_{25}$ & 41.64 & 64.45 & 49.54 & 73.80 & 54.10 & 82.74\\
CT-CLIP & Nature BME$_{26}$ & 28.57 & 44.61 & 46.20 & 66.93 & 58.36 & 82.92\\
Merlin & Nature$_{26}$ & 35.26 & 64.17 & 49.54 & 75.60 & \cII{68.69} & \cII{90.22}\\
\midrule
\textbf{Lesion-CLIP} & \textbf{Ours} & \cI{\textbf{51.67}} & \cI{\textbf{68.28}} & \cI{\textbf{57.14}} & \cI{\textbf{78.77}} & \cI{\textbf{70.21}} & \cI{\textbf{90.51}}\\
\bottomrule
\end{tabular}
\end{table*}

\textbf{Linear Probing and Data Efficiency.} 
To evaluate representation transferability, we conduct linear probing across varying supervision scales. In Tables~\ref{table_comp_in_lp} and~\ref{table_comp_ex}, we compare Lesion-CLIP with Radiomics~\citep{van2017computational}, 2D VLP-based CLIP~\citep{radford2021learning} and BiomedCLIP~\citep{zhang2025multimodal}, and 3D VLP-based fVLM~\citep{shui2025largescale}, RadCLIP~\citep{lu2025radclip}, ViSD-Boost~\citep{cao2025boosting}, CT-CLIP~\citep{hamamci2026generalist}, and Merlin~\citep{blankemeier2026merlin}. On LiLA, linear probing of Lesion-CLIP with merely 1\% of the labeled data achieves an accuracy of 62.54\%, further elevating the performance ceiling beyond the zero-shot baseline, while on MSWAL, Lesion-CLIP consistently outperforms competing methods across all fractions, reaching an accuracy of 70.21\% and an AUC of 90.51\% under full  supervision. Notably, although Radiomics leverages privileged 3D masks, it still falls short of Lesion-CLIP. Appendix~\ref{app_pcp} further details the robust category-wise performance of Lesion-CLIP on MSWAL.

\begin{table*}[!t]
\setlength{\tabcolsep}{4pt}
\renewcommand{\arraystretch}{0.9}
\caption{Comparison of different VLP methods for lesion attribute generation on the LiLA dataset. Best results are highlighted as \colorbox{first}{\textbf{first}}, \colorbox{second}{second}, and \colorbox{third}{third}.}
\label{table_comp_attribute}
\centering
\fontsize{9.5pt}{11pt}\selectfont
\begin{tabular}{ccccccc}
\toprule
Method & GREEN (\%) & BLEU-1 (\%) & BLEU-2 (\%) & BLEU-3 (\%) & BLEU-4 (\%) & ROUGE-L (\%) \\
\midrule
CLIP & 27.23 & 30.32 & 20.84 & 16.50 & 13.63 & \cIII{34.95}\\
BiomedCLIP & \cII{29.80} & 26.77 & 18.24 & 14.14 & 11.35 & \cII{35.05}\\
fVLM & 26.88 & 31.65 & \cIII{21.63} & \cIII{17.09} & \cIII{14.13} & 34.29\\
RadCLIP & 25.37 & \cII{34.52} & \cII{23.19} & \cII{18.61} & \cII{15.98} & 30.76\\
ViSD-Boost & 17.08 & 22.79 & 14.19 & 10.72 & 8.48 & 28.33\\
CT-CLIP & 22.92 & 29.70 & 19.55 & 15.23 & 12.48 & 32.20\\
Merlin & \cIII{28.02} & 24.19 & 16.29 & 12.52 & 9.71 & 34.04\\
\midrule
\textbf{Lesion-CLIP} & \cI{\textbf{45.59}} & \cI{\textbf{53.06}} & \cI{\textbf{43.39}} & \cI{\textbf{38.13}} & \cI{\textbf{34.67}} & \cI{\textbf{46.67}}\\
\textit{Text-Only} & 22.38 & 26.80 & 17.55 & 13.30 & 10.06 & 31.42\\
\textit{Random Tokens} & 22.05 & \cIII{32.87} & 20.67 & 14.46 & 10.37 & 28.42\\
\textit{Shuffled Images} & 21.08 & 31.55 & 19.04 & 13.22 & 9.43 & 26.78\\
\bottomrule
\end{tabular}
\end{table*}

\subsection{Generative Evaluation}

To evaluate our model's capability to capture fine-grained phenotypic descriptions beyond discrete categories, we perform free-text lesion attribute generation by aligning the learned visual representations with a lightweight LLM, Qwen3-4B-Instruct-2507~\citep{yang2025qwen3}. The complete attribute generation workflow and detailed experimental setup are provided in Appendices~\ref{app_dlag} and~\ref{app_id}, respectively. As summarized in Table~\ref{table_comp_attribute}, Lesion-CLIP achieves a GREEN score of 45.59\%, representing a 15.79\% absolute improvement over the second-best method, which highlights its enhanced clinical semantic consistency. In addition, it yields a BLEU-4 of 34.67\% and a ROUGE-L of 46.67\%, demonstrating robust lexical fidelity. Notably, further visual-side ablations, including the text-only, random-token, and shuffled-image settings, all lead to severe performance degradation, confirming that the generated attribute descriptions are indeed grounded in lesion-specific visual cues. To complement these quantitative findings, qualitative case studies are provided in Appendix~\ref{app_cs}.

\begin{figure*}[!t]
    \centering
    \includegraphics[width=0.9\linewidth]{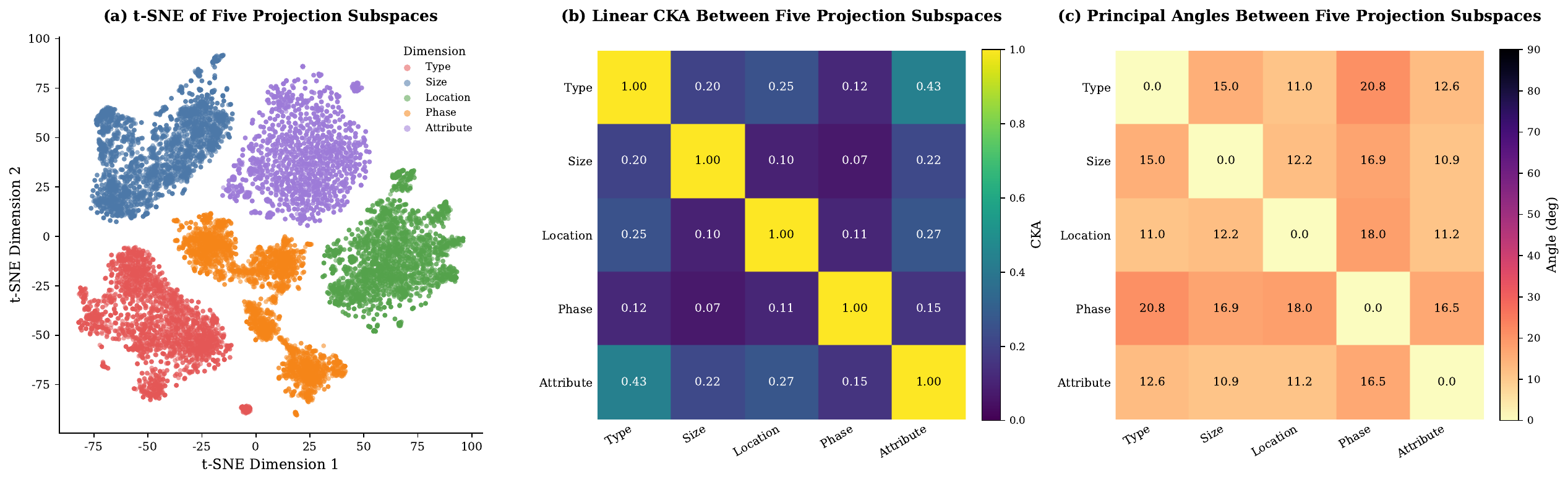}
    \caption{Geometry of the five Lesion-CLIP projection subspaces on the LiLA dataset.}
    \label{subspace_vis}
\end{figure*}

\subsection{Subspace Analysis}

We first analyze the geometric structure of the five dimension-specific projection subspaces on the LiLA dataset. As depicted in Fig.~\ref{subspace_vis}, t-SNE~\citep{van2008visualizing} projections reveal distinct clusters for each semantic dimension. This separation is further substantiated by low linear Centered Kernel Alignment (CKA)~\citep{kornblith2019similarity} similarity scores between subspaces (mean $<0.2$), indicating minimal redundancy in the learned feature spaces. In addition, the principal angles between subspaces remain consistently significant ($>10^\circ$), demonstrating that Lesion-CLIP maintains distinct representation manifolds even for semantically related dimensions like type and attribute. These geometric properties suggest that Lesion-CLIP effectively avoids inter-dimensional collapse, thereby preserving the semantic specificity of each learned dimension. A comprehensive extension of this analysis to the external MSWAL dataset, which demonstrates consistent subspace geometry across diverse clinical domains, is provided in Appendix~\ref{app_sa}.

\begin{table*}[!t]
\setlength{\tabcolsep}{4pt}
\renewcommand{\arraystretch}{0.9}
\caption{Ablation study on the impact of decoupling levels on zero-shot lesion prediction on the LiLA dataset. Best results are highlighted as \colorbox{first}{\textbf{first}}, \colorbox{second}{second}, and \colorbox{third}{third}.}
\label{table_ablation_in_zero}
\centering
\fontsize{9.5pt}{11pt}\selectfont
\begin{tabular}{ccccccccc}
\toprule
\multicolumn{3}{c}{Decoupling Level} & \multicolumn{2}{c}{Type} & \multicolumn{2}{c}{Size} & \multicolumn{2}{c}{Location} \\
\midrule
Data & Space & Direction & ACC (\%) & AUC (\%) & ACC (\%) & MAE & ACC (\%) & AUC (\%) \\
\midrule
$\times$ & $\times$ & $\times$ & 22.69 & 69.85 & 40.78 & \cIII{0.91} & 34.55 & 64.91\\
$\checkmark$ & $\times$ & $\times$ & \cIII{58.93} & \cIII{81.48} & \cIII{65.09} & \cII{0.43} & \cIII{68.73} & \cIII{78.97}\\
$\checkmark$ & $\checkmark$ & $\times$ & \cII{60.38} & \cII{82.82} & \cII{66.98} & \cI{\textbf{0.39}} & \cII{71.38} & \cII{79.02}\\
\textbf{$\checkmark$} & \textbf{$\checkmark$} & \textbf{$\checkmark$} & \cI{\textbf{62.21}} & \cI{\textbf{84.35}} & \cI{\textbf{67.64}} & \cI{\textbf{0.39}} & \cI{\textbf{72.84}} & \cI{\textbf{80.34}}\\
\bottomrule
\end{tabular}
\end{table*}

\begin{table*}[!t]
\setlength{\tabcolsep}{4pt}
\renewcommand{\arraystretch}{0.9}
\caption{Ablation study on the impact of decoupling levels on computation cost and lesion classification under linear probing settings with varying labeled data ratios on the MSWAL dataset. Best results are highlighted as \colorbox{first}{\textbf{first}}, \colorbox{second}{second}, and \colorbox{third}{third}.}
\label{table_ablation_out}
\centering
\fontsize{9.5pt}{11pt}\selectfont
\begin{tabular}{cccccccccc}
\toprule
\multicolumn{3}{c}{Decoupling Level} & \multicolumn{3}{c}{Computational Cost} & \multicolumn{2}{c}{1\% Data} & \multicolumn{2}{c}{100\% Data} \\
\midrule
Data & Space & Direction & Params (M) & FLOPs (G) & VRAM (GB) & ACC (\%) & AUC (\%) & ACC (\%) & AUC (\%) \\
\midrule
$\times$ & $\times$ & $\times$ & \cI{\textbf{130.12}} & \cI{\textbf{380.77}} & \cI{\textbf{2.22}} & 46.50 & 56.59 & 57.75 & 84.71\\
$\checkmark$ & $\times$ & $\times$ & \cI{\textbf{130.12}} & \cI{\textbf{380.77}} & \cI{\textbf{2.22}} & \cIII{49.85} & \cIII{58.16} & \cIII{64.44} & \cIII{87.30}\\
$\checkmark$ & $\checkmark$ & $\times$ & \cII{131.17} & \cI{\textbf{380.77}} & \cII{\textbf{2.32}} & \cII{50.46} & \cII{61.28} & \cII{69.30} & \cII{89.62}\\
\textbf{$\checkmark$} & \textbf{$\checkmark$} & \textbf{$\checkmark$} & \cII{131.17} & \cI{\textbf{380.77}} & \cII{\textbf{2.32}} & \cI{\textbf{51.67}} & \cI{\textbf{68.28}} & \cI{\textbf{70.21}} & \cI{\textbf{90.51}}\\
\bottomrule
\end{tabular}
\end{table*}

\subsection{Ablation Study}

To systematically evaluate the architectural choices of Lesion-CLIP, we conduct a progressive ablation study on the levels of decoupling under identical supervision, analyzing zero-shot prediction on LiLA and downstream linear probing on MSWAL. Starting from the baseline configuration ($\times \times \times$) with combinatorial prompts, introducing data decoupling ($\checkmark \times \times$) yields a substantial performance improvement across all three evaluated semantic dimensions, as presented in Tables~\ref{table_ablation_in_zero} and~\ref{table_ablation_out}. Specifically, zero-shot type accuracy surges from 22.69\% to 58.93\%, while the 100\% data linear probing accuracy increases by 6.69\%, underscoring that decomposing holistic clinical texts into distinct dimensions is fundamental to mitigating semantic sparsity. Incorporating space decoupling ($\checkmark \checkmark \times$) further enhances representation granularity, reducing the zero-shot size MAE to 0.39. Finally, integrating direction decoupling to form the complete Lesion-CLIP framework ($\checkmark \checkmark \checkmark$) consistently delivers the best performance across all settings. Notably, the complete decoupling design introduces a negligible overall parameter increase of only 1.05M, virtually zero additional visual inference FLOPs and a minimal visual inference peak allocated VRAM increase of 0.10 GB.
\section{Conclusion}

In this work, we present Lesion-CLIP, a disentangled VLP framework for multi-dimensional lesion understanding. By systematically addressing \textit{what}, \textit{where}, and \textit{how} to align, our method reconfigures medical VLP from coarse-grained matching to fine-grained, lesion-level semantic parsing. To support this framework, we curate LiLA, a pathology-calibrated multi-dimensional 3D CT lesion dataset providing rich, localized cross-modal supervision. Extensive experiments on LiLA and the public MSWAL dataset demonstrate that Lesion-CLIP achieves state-of-the-art performance across both discriminative and generative tasks.

\textbf{Limitations and Future Work.} 
While Lesion-CLIP achieves promising performance, it currently relies on pre-localized 3D lesion patches and is primarily validated on abdominal CT data. Moreover, semantically related but non-identical attribute descriptions may still be treated as negatives during contrastive learning. Future work will focus on developing an end-to-end joint analysis framework while expanding our multi-dimensional pretraining to diverse anatomical regions and other imaging modalities, and exploring semantic-aware contrastive objectives to better handle such false negatives.


\bibliographystyle{plainnat}
\bibliography{main}

\clearpage

\beginappendix
\section{Dataset Details}
\label{app_dd}

\subsection{Dataset Comparison}
\label{app_dc}

As detailed in Table~\ref{table_comp_dataset}, we compare our curated LiLA dataset with representative CT benchmarks across spatial modalities, granularity, and clinical calibration. While existing large-scale datasets either focus on 2D slices with bounding boxes, such as DeepLesion~\citep{yan2018deeplesion} and CT-Bench~\citep{zhu2026ct}, or provide full 3D scans only at a coarse, scan-level granularity with high semantic sparsity, like CT-RATE~\citep{hamamci2026generalist}, Rad-ChestCT~\citep{draelos2021machine}, and MedVL-CT69K~\citep{shui2025largescale}, LiLA bridges this gap by offering a massive collection of 30,134 lesions annotated at a fine-grained, 3D lesion level. Furthermore, unlike segmentation-only 3D benchmarks such as LiTS~\citep{bilic2023liver} and MSWAL~\citep{wu2025mswal}, which lack clinical narratives or text-only datasets without spatial boundaries, LiLA integrates both voxel-level 3D lesion masks and detailed text reports, enabling multi-dimensional supervision for lesion understanding. Crucially, while existing medical VLP datasets primarily rely on noisy labels parsed from clinical reports, LiLA distinguishes itself by incorporating pathology calibration, establishing a high-quality resource for multi-dimensional lesion understanding.

\begin{table*}[!h]
\setlength{\tabcolsep}{4pt}
\renewcommand{\arraystretch}{0.9}
\centering
\begin{threeparttable}
\caption{Comparison of LiLA with representative CT datasets.}
\label{table_comp_dataset}
\fontsize{9.5pt}{11pt}\selectfont
\begin{tabular}{ccccccc}
\toprule
Dataset & Modality & Granularity & \#Scans & \#Lesions & Annotation & Pathology Calibration\\
\midrule
\multicolumn{7}{c}{2D Lesion-Level Datasets}\\
\midrule
DeepLesion & 2D CT & Lesion & 34K & 34K & Box & $\times$\\
CT-Bench & 2D CT & Lesion & 8K & 20K & Box \& Report & $\times$\\
\midrule
\multicolumn{7}{c}{3D Scan-Level Datasets}\\
\midrule
CT-RATE & 3D CT & Scan & 26K & - & Report & $\times$\\
Rad-ChestCT & 3D CT & Scan & 36K & - & Report & $\times$\\
MedVL-CT69K & 3D CT & Scan & 272K & - & Report & $\times$\\
\midrule
\multicolumn{7}{c}{3D Lesion-Level Datasets}\\
\midrule
LiTS & 3D CT & Lesion & 201 & 2K & Mask & $\times$\\
MSWAL & 3D CT & Lesion & 694 & 3K\tnote{*} & Mask & $\times$\\
\textbf{LiLA} & \textbf{3D CT} & \textbf{Lesion} & \textbf{6K} & \textbf{30K} & \textbf{Mask \& Report} & \textbf{$\checkmark$}\\
\bottomrule
\end{tabular}
\begin{tablenotes}
    \footnotesize
    \item[*] The number is calculated based on the released subset of data.
\end{tablenotes}
\end{threeparttable}
\end{table*}

\subsection{Dataset Statistics}
\label{app_ds}

\begin{figure*}[!h]
    \centering
    \includegraphics[width=0.9\linewidth]{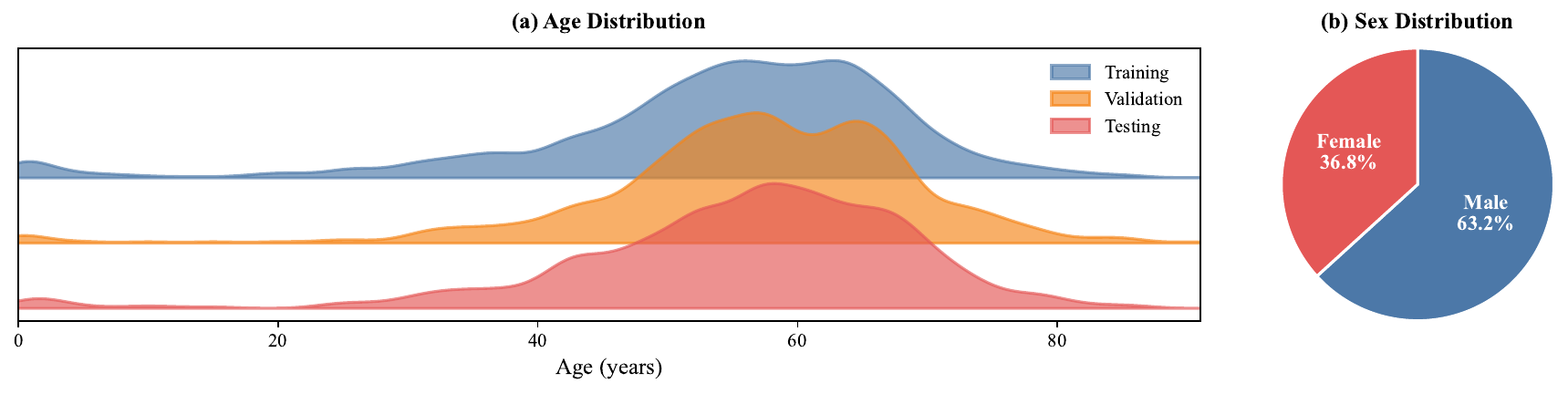}
    \caption{Patient demographic distribution on the LiLA dataset.}
    \label{patient_distribution}
\end{figure*}

\begin{figure*}[!h]
    \centering
    \includegraphics[width=0.9\linewidth]{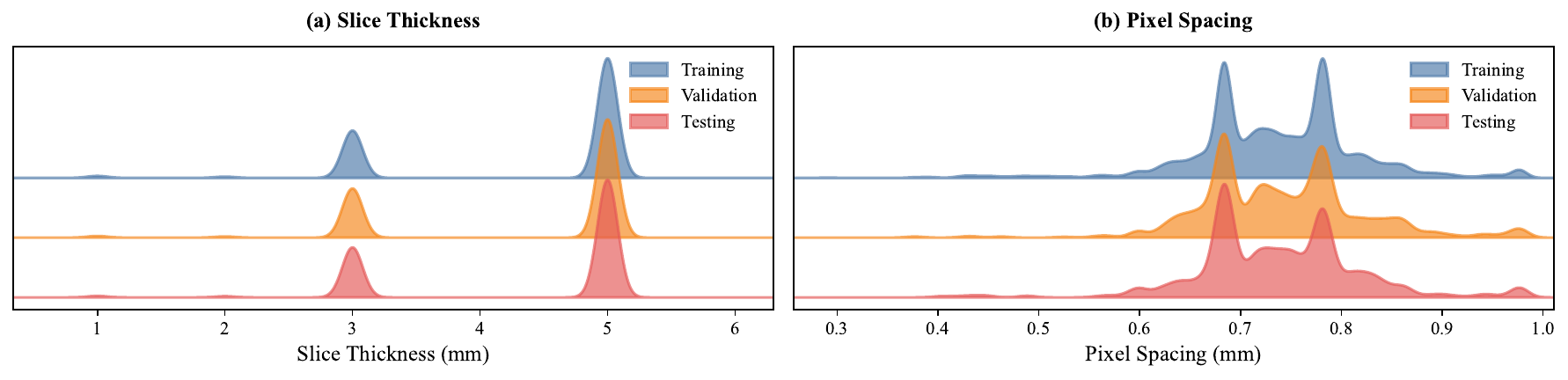}
    \caption{CT acquisition parameter distribution on the LiLA dataset.}
    \label{scan_distribution}
\end{figure*}

\begin{figure*}[!h]
    \centering
    \includegraphics[width=0.9\linewidth]{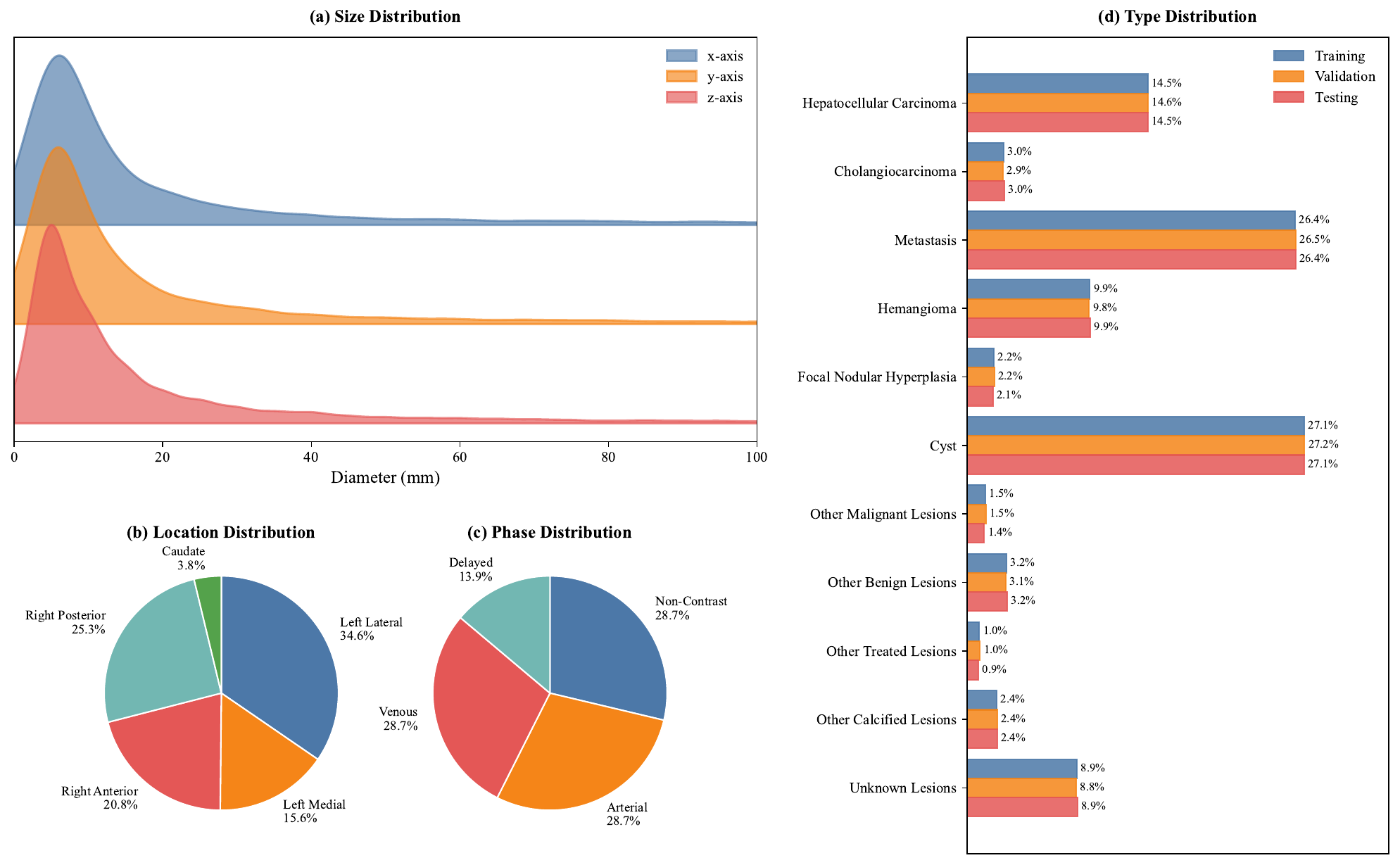}
    \caption{Lesion data distribution on the LiLA dataset.}
    \label{lesion_distribution}
\end{figure*}

\begin{figure*}[!h]
    \centering
    \includegraphics[width=0.6\linewidth]{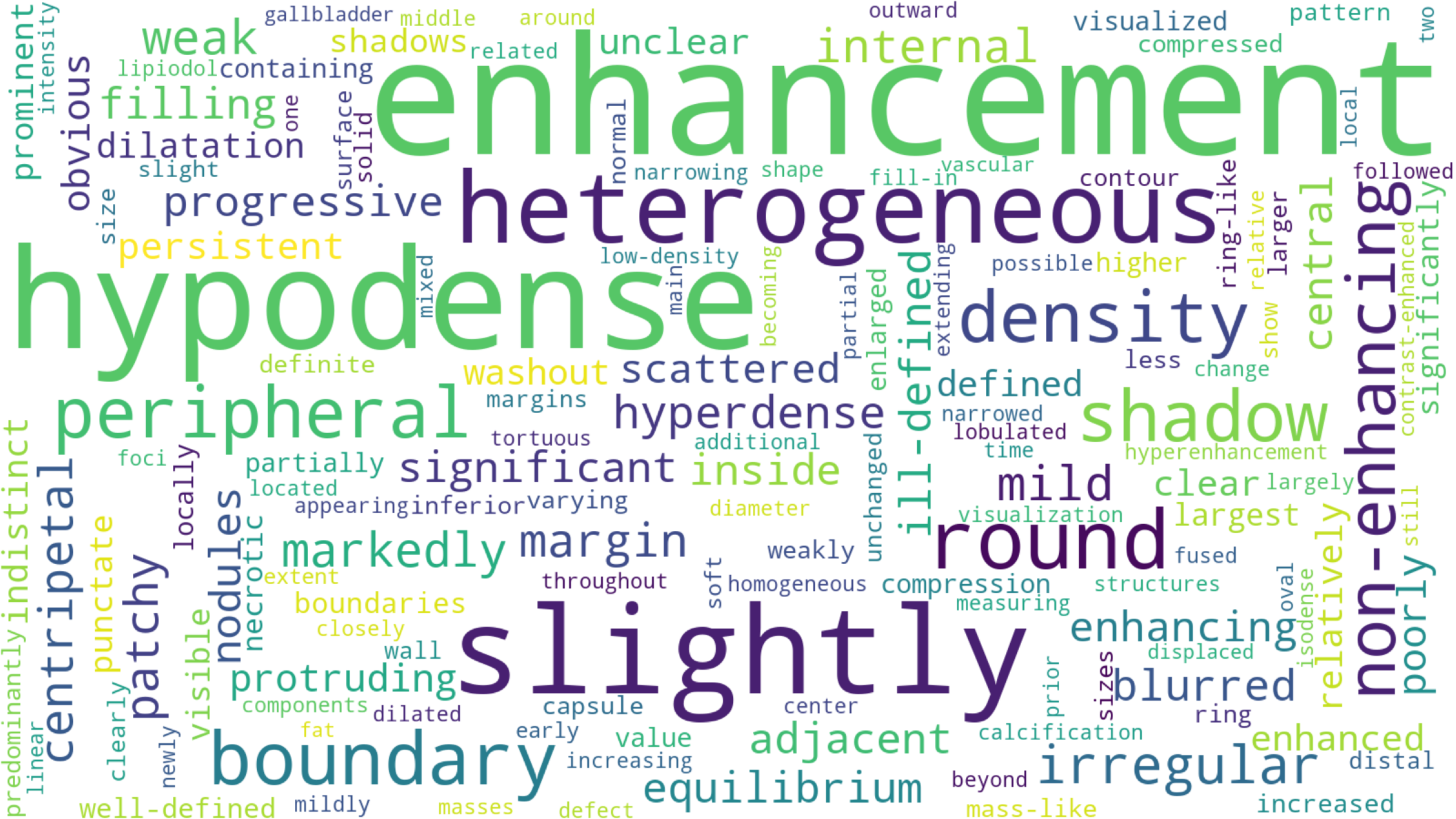}
    \caption{Lesion attribute word cloud on the LiLA dataset.}
    \label{attribute_wordcloud}
\end{figure*}

\begin{figure*}[!h]
    \centering
    \includegraphics[width=0.9\linewidth]{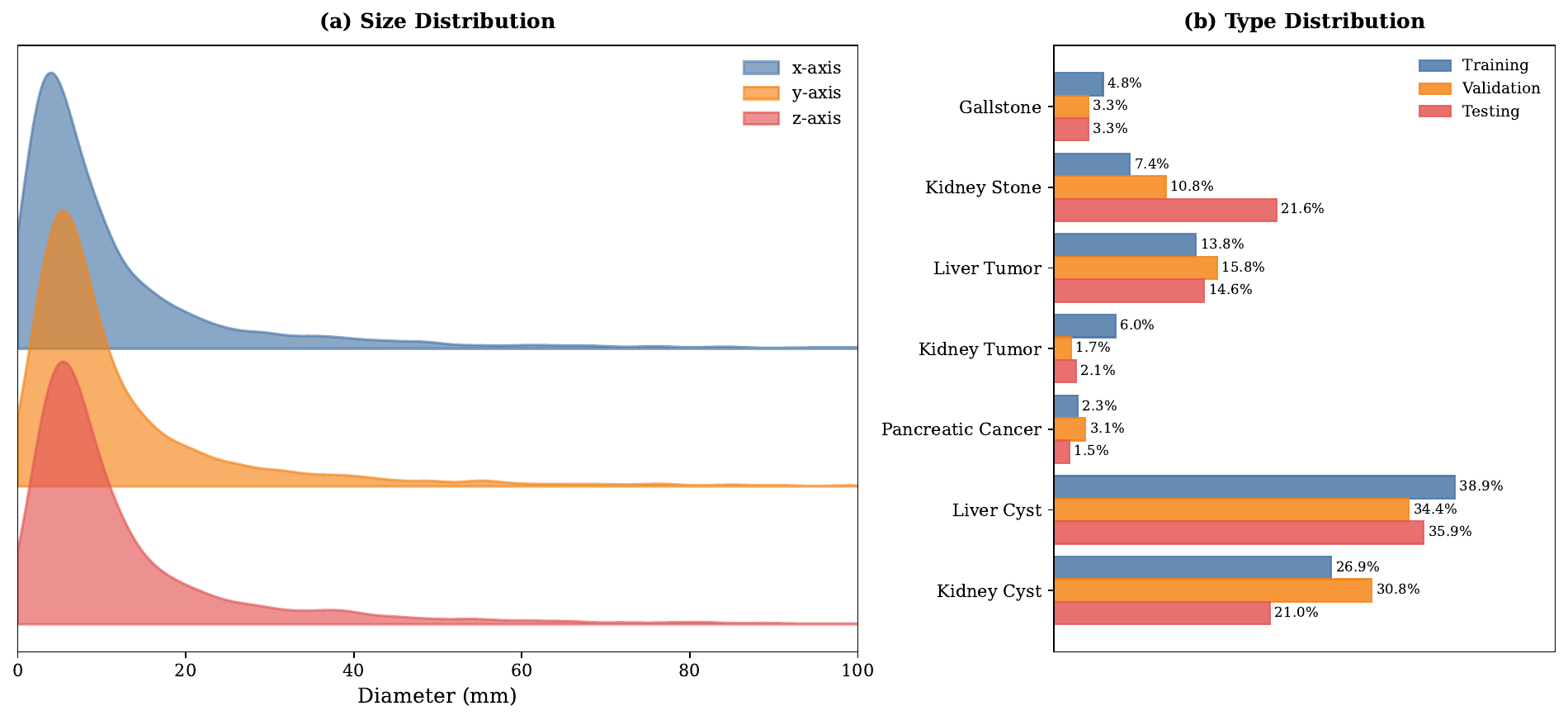}
    \caption{Lesion data distribution on the MSWAL dataset.}
    \label{mswal_lesion_distribution}
\end{figure*}

\subsection{Prompt Design for Text Grounding}
\label{app_pdtg}

\definecolor{PromptPurple}{HTML}{645FEE}
\definecolor{VarType}{HTML}{4C46A6}
\definecolor{VarSize}{HTML}{6E638F}
\definecolor{VarImpressions}{HTML}{7257C8}
\definecolor{VarFindings}{HTML}{3F5FA8}
\definecolor{VarVocabulary}{HTML}{7E6AA8}
\definecolor{VarLocation}{HTML}{9B5C8F}
\definecolor{VarAttribute}{HTML}{4F6F9F}

\lstdefinestyle{promptstyle}{
  basicstyle=\small\linespread{0.9}\ttfamily,
  breaklines=true,
  breakatwhitespace=false,
  columns=fullflexible,
  keepspaces=true,
  literate=
    {{\{type\}}}{{\textcolor{VarType}{\{type\}}}}{6}%
    {{\{size}\}}{{\textcolor{VarSize}{\{size\}}}}{6}%
    {{\{impressions\}}}{{\textcolor{VarImpressions}{\{impressions\}}}}{13}%
    {{\{findings\}}}{{\textcolor{VarFindings}{\{findings\}}}}{10}%
    {{\{vocabulary\}}}{{\textcolor{VarVocabulary}{\{vocabulary\}}}}{12}%
    {{\{location\}}}{{\textcolor{VarLocation}{\{location\}}}}{10}%
    {{\{attribute\}}}{{\textcolor{VarAttribute}{\{attribute\}}}}{11}%
}

\begin{tcblisting}{
  title=System Prompt,
  colback=PromptPurple!3,
  colframe=PromptPurple,
  colbacktitle=PromptPurple,
  coltitle=white,
  breakable,
  listing only,
  listing options={style=promptstyle}
}
You are a medical imaging text grounding expert. Your task is to ground a target lesion in the {findings} of a radiology report using the provided {type}, {size}, and auxiliary context from {impressions}, and then return two fields: {location} and {attribute}.

Input fields:
- {type}: the curated label of the target lesion.
- {size}: a size clue used to identify the target lesion when multiple lesions are described.
- {impressions}: auxiliary context for interpreting the report.
- {findings}: the only source text for determining {location} and extracting {attribute}.

Location vocabulary:
Map the target lesion to one category in the fixed location vocabulary {vocabulary} for the corresponding anatomy. The vocabulary is anatomy-specific and includes "other regions".
- {vocabulary}: [...]

Instructions:
1. Identify the target lesion. Use {type} as the primary target label. Use {size} only as an auxiliary clue to match the target lesion.

2. Use {findings} as the extraction source. {impressions} may be used for context, but do not copy {attribute} from the {impressions} section.

3. Determine {location}. Use the anatomical location phrase of the target lesion to assign one category from the fixed location vocabulary {vocabulary}.

4. Extract {attribute}. {attribute} should describe imaging appearance, including density or signal intensity, morphology, margin, enhancement pattern, internal components, treatment-related appearance, and relevant adjacent-structure involvement.
- Do not include anatomical location words.
- Do not include explicit size values.
- Do not include reporting fillers such as "seen", "noted", "visualized", "also seen", or equivalent connectors unless they are necessary for grammaticality.
- Retain tightly associated perilesional findings, such as adjacent invasion, ductal or vascular changes, or treatment material, when they are part of the target lesion description.

5. Handle missing information. If the target lesion location cannot be determined from {findings} or mapped to {vocabulary}, return "other regions" for {location}. If the target lesion attribute cannot be matched in {findings}, return an empty string for {attribute}. 

6. Return only {location} and {attribute}, without additional explanations.
\end{tcblisting}

\begin{tcblisting}{
  title=User Prompt,
  colback=PromptPurple!3,
  colframe=PromptPurple,
  colbacktitle=PromptPurple,
  coltitle=white,
  breakable,
  listing only,
  listing options={style=promptstyle}
}
Please process the following lesion information entry:

Type: {type}
Size: {size}
Impressions: {impressions}
Findings: {findings}

Return {location} and {attribute} according to the system instruction.
\end{tcblisting}

\subsection{Prompt Templates for Vision-Language Pretraining}
\label{app_ptvlp}

\begin{table*}[!h]
\setlength{\tabcolsep}{4pt}
\renewcommand{\arraystretch}{0.9}
\caption{Implemented prompt templates for multi-dimensional VLP.}
\label{table_prompt}
\centering
\fontsize{9.5pt}{11pt}\selectfont
\begin{tabular}{cc}
\toprule
Dimension & Prompt Template\\
\midrule
Type & This is a CT patch of \{type\}.\\
Size & This is a CT patch of a lesion \{size\}.\\
Location & This is a CT patch of a lesion located in \{location\}.\\
Phase & This is a CT patch of a lesion in the \{phase\} phase.\\
Attribute & This is a CT patch of a lesion characterized by \{attribute\}.\\
\bottomrule
\end{tabular}
\end{table*}

\section{Details of Lesion Attribute Generation}
\label{app_dlag}

\begin{figure*}[!h]
    \centering
    \includegraphics[width=0.9\linewidth]{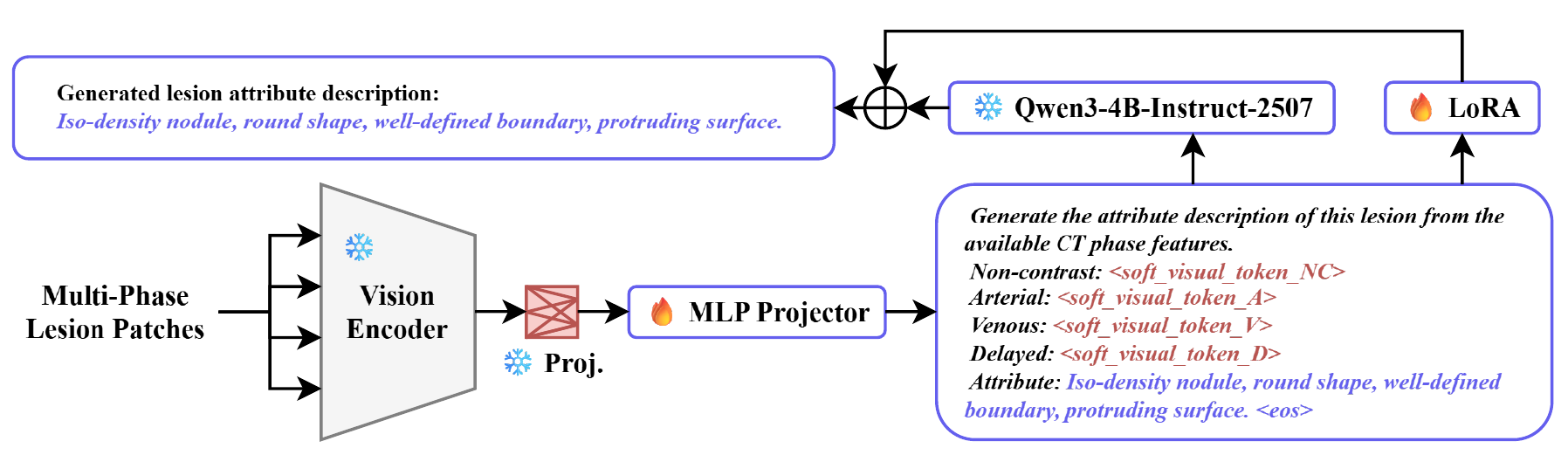}
    \caption{Schematic of LLM-driven lesion attribute generation. The red font highlights the phase-specific soft visual tokens aligned from the multi-phase lesion patches, while the purple font denotes the target lesion attribute descriptions used for loss optimization.
}
    \label{attr_gen}
\end{figure*}

As illustrated in Fig.~\ref{attr_gen}, to generate free-text lesion attribute descriptions, we derive visual representations of multi-phase lesion patches from each VLP method using its frozen vision encoder and inherent projector. These representations are then aligned with a lightweight LLM, Qwen3-4B-Instruct-2507, via a two-layer Multi-Layer Perceptron (MLP). Specifically, the aligned visual representations are mapped into the input embedding space of the LLM to serve as soft visual tokens. Combined with a clinically oriented instruction, the LLM is prompted to generate lesion attribute descriptions. For cases with missing phases, the corresponding phase prefixes and their aligned soft visual tokens are simply omitted from the input prompt. During fine-tuning, we apply Low-Rank Adaptation (LoRA)~\citep{hu2022lora} under a Causal Language Modeling (CLM) loss. The CLM loss can be written as:
\begin{equation}
    \mathcal{L}_{\text{CLM}} = - \sum_{t=1}^{T} \log P_{\theta}(y_t \mid y_{<t}, \mathbf{V}, \mathbf{X}_{\text{inst}}),
\end{equation}
where $\theta$ denotes the trainable parameters including the MLP projector and LoRA adapters, $y_t$ is the $t$-th token of the target lesion attribute description, $y_{<t}$ represents the previously generated tokens, $\mathbf{V}$ is the sequence of aligned soft visual tokens, and $\mathbf{X}_{\text{inst}}$ represents the clinical instruction tokens.

\section{Implementation Details} 
\label{app_id}

All experiments were performed using PyTorch 2.5.0 on an NVIDIA A800 GPU under Ubuntu 22.04. CT intensity values were clipped to $[-1000, 1000]$ Hounsfield units and linearly normalized to $[-1, 1]$ as network input. Model selection was consistently determined by peak validation performance. For all LLM-related processes, including text grounding and attribute generation, we consistently employed greedy decoding with the temperature set to 0 to ensure deterministic and reproducible outputs.

Lesion-CLIP was trained for 50 epochs with a batch size of 16, using the AdamW optimizer with a learning rate of $1 \times 10^{-4}$ and a weight decay of $1 \times 10^{-2}$, which took approximately 55.7 hours. CT-ViT~\citep{hamamci2024generatect} was adopted as the foundation for the vision encoder architecture. Specifically, the 3D ViT encoder was trained from scratch using a $4 \times 4 \times 4$ patch size and comprised 4 spatial and 4 temporal Transformer layers. Conversely, the text encoder was initialized with the pretrained weights of BiomedVLP-CXR-BERT-specialized~\citep{boecking2022making} and kept frozen during training. For the projection layers, we set the feature sizes defined in Sec.~\ref{dssd} to $D_v = 512$, $D_t = 512$, and $D = 512$. All projectors are implemented as bias-free linear layers using orthogonal initialization with a gain of 1.0. The learnable log scale parameter for each dimension was initialized to $\theta_m = 2.659$, corresponding to the standard CLIP temperature of 0.07~\citep{radford2021learning}. Mixed-precision training with FP16 autocasting was employed to accelerate computation. 

Throughout this work, we use zero-shot classification in the sense of CT-CLIP~\citep{hamamci2026generalist}: inference with the pretrained encoders alone, with no task-specific parameters trained or gradient-updated for the target. For linear probing, a single linear classifier was trained on the image latent features extracted from the frozen pretrained Lesion-CLIP model. Specifically, it was trained using the AdamW optimizer with a batch size of 16, a learning rate of $1 \times 10^{-2}$, and a weight decay of $1 \times 10^{-2}$ over 500 epochs. For the low-data settings, the 1\% and 10\% subsets are drawn over the lesion patches of the training split using a fixed random seed, and the same index list is reused for all methods. For attribute generation, an MLP projector was designed to map the visual representations to the input space of Qwen3-4B-Instruct-2507. To match the hidden size of the LLM, this projector was configured with a hidden size of 2048 and an output size of 2560, with its learnable scaling factor initialized to 0.1 to balance visual and text magnitudes. The LLM was fine-tuned using LoRA with a rank of $r = 8$, $\alpha = 16$, and a dropout rate of $0.05$. This optimization was performed for 5 epochs with a batch size of 8, using the AdamW optimizer with a learning rate of $1 \times 10^{-4}$ and a weight decay of $1 \times 10^{-4}$ under BF16 precision. For all competing methods, input patches were resized to match each pretrained encoder's native resolution. For 2D CLIP and BiomedCLIP, we extracted the central axial slice and replicated it into a three-channel format.

\section{Detailed Results}
\label{app_dr}

\subsection{Comparison with Fully Supervised Models}
\label{app_cfsm}

\begin{figure*}[!h]
    \centering
    \includegraphics[width=0.8\linewidth]{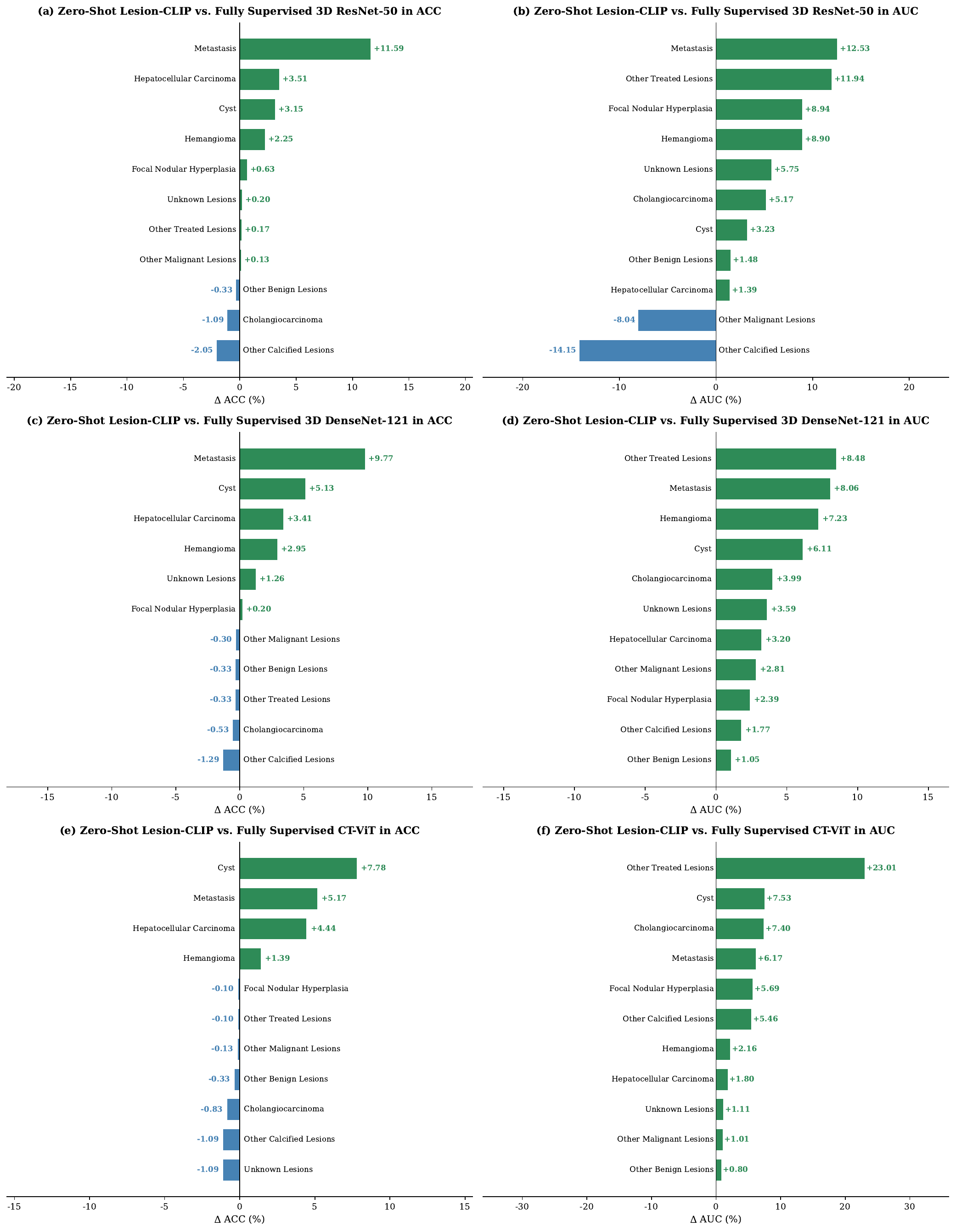}
    \caption{Zero-shot Lesion-CLIP is competitive with fully supervised models on the LiLA dataset.}
    \label{delta}
\end{figure*}

To complement Table~\ref{table_comp_in_sup}, Fig.~\ref{delta} provides a class-by-class breakdown of Lesion-CLIP's zero-shot performance against fully supervised models across all 11 lesion types in LiLA. Notably, while zero-shot accuracy fluctuates across categories, Lesion-CLIP demonstrates a consistent advantage in AUC, outperforming CT-ViT and 3D DenseNet-121 in all categories, and 3D ResNet-50 in 9 out of 11, indicating robust ranking capability.

\subsection{Per-Phase Performance}
\label{app_ppp}

\begin{figure*}[!h]
    \centering
    \includegraphics[width=0.9\linewidth]{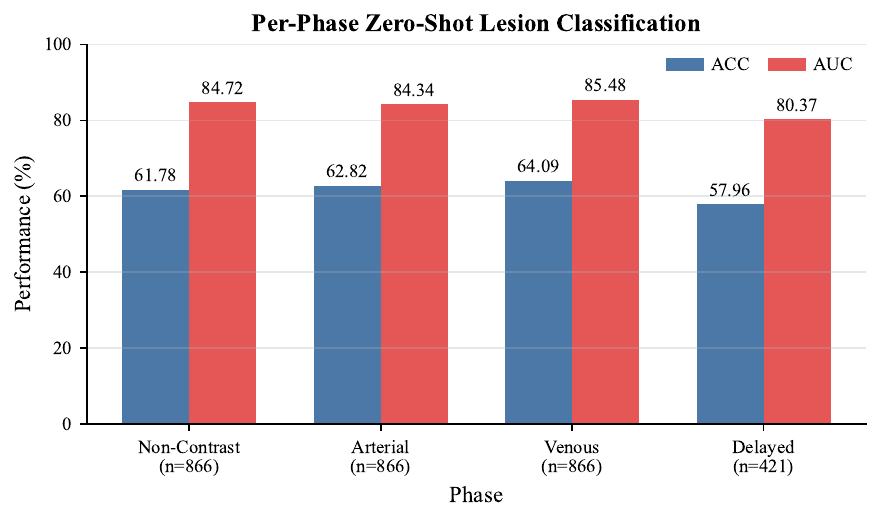}
    \caption{Zero-shot lesion classification performance of Lesion-CLIP across different imaging phases on the LiLA dataset.}
    \label{phase_bar}
\end{figure*}

To further validate the multi-phase robustness of Lesion-CLIP, we evaluate its zero-shot lesion classification performance across individual imaging phases on LiLA. As presented in Fig.~\ref{phase_bar}, the model achieves consistently stable accuracy and AUC across non-contrast (61.78\% / 84.72\%), arterial (62.82\% / 84.34\%), and venous (64.09\% / 85.48\%) phases, with a moderate decrease in the delayed (57.96\% / 80.37\%) phase due to its smaller sample size. Notably, as 3D masks were originally annotated on venous-phase images and propagated via registration, the peak performance on the venous phase is partly attributable to its superior annotation fidelity.

\subsection{Per-Class Performance}
\label{app_pcp}

\begin{figure*}[!h]
    \centering
    \includegraphics[width=0.9\linewidth]{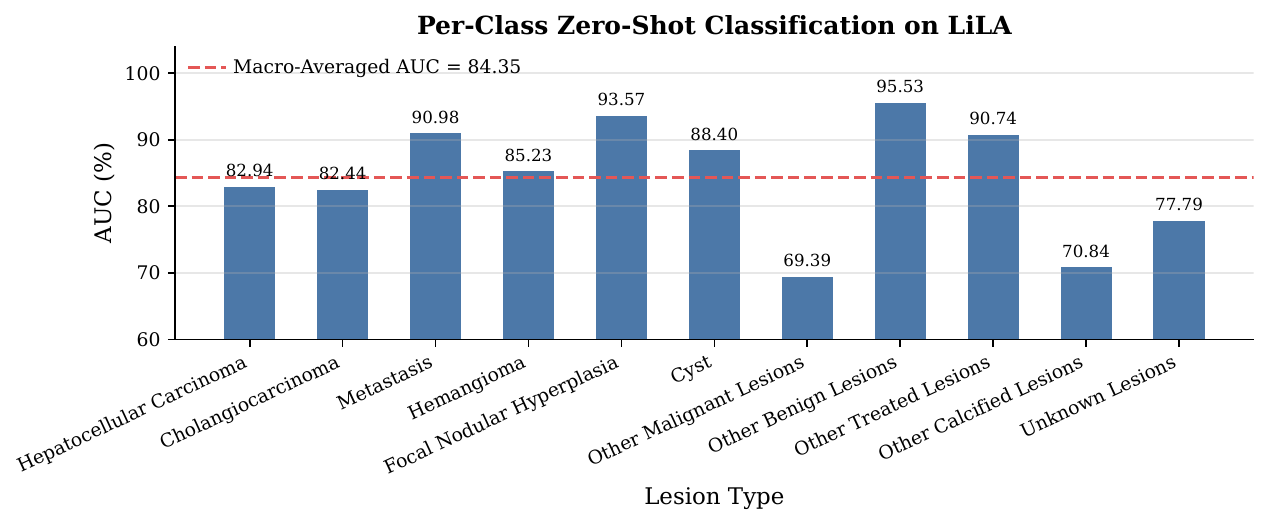}
    \caption{Per-class zero-shot lesion classification performance of Lesion-CLIP on the LiLA dataset.}
    \label{cls_bar_lila}
\end{figure*}

Fig.~\ref{cls_bar_lila} illustrates the per-class zero-shot AUC performance across the 11 lesion types on the LiLA dataset. Lesion-CLIP achieves a macro-averaged AUC of 84.35\%, with performance remaining reasonably balanced across classes. Specifically, 8 of the 11 types exceed an AUC of 80\%, and even the lowest-performing class remains close to 70\%. 

\begin{figure*}[!h]
    \centering
    \includegraphics[width=0.9\linewidth]{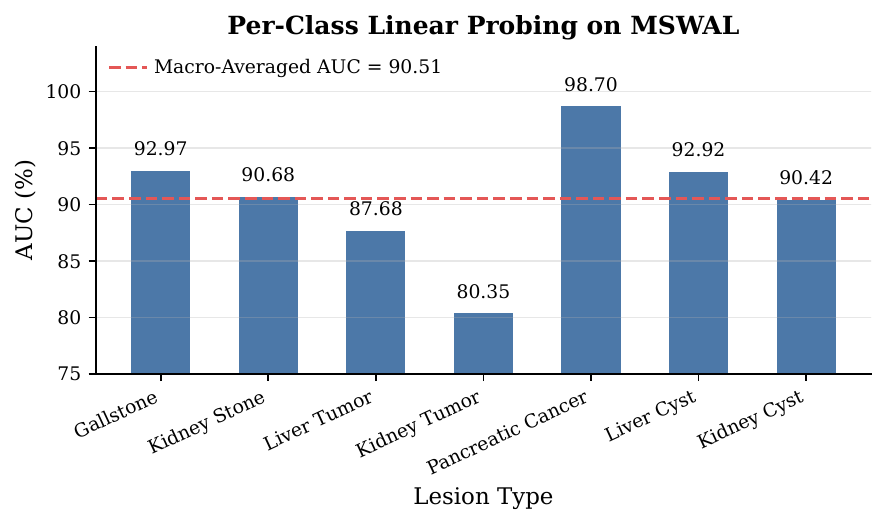}
    \caption{Per-class lesion classification performance of Lesion-CLIP under full data linear probing on the MSWAL dataset.}
    \label{cls_bar_mswal}
\end{figure*}

To further investigate whether Lesion-CLIP generalizes to unseen anatomical domains and captures fine-grained features rather than relying on organ-level shortcuts, we break down the linear probing performance by class on MSWAL in Fig.~\ref{cls_bar_mswal}. Although pretrained solely on liver-centric data, Lesion-CLIP demonstrates strong cross-organ feature transferability, achieving a 98.70\% AUC on pancreatic cancer and 90.42\% AUC on kidney cysts. Crucially, the model's resistance to anatomical shortcut learning is validated by its precise intra-organ discrimination in multi-pathology organs. It successfully differentiates kidney stones (90.68\% AUC), kidney cysts (90.42\% AUC), and kidney tumors (80.35\% AUC) within the renal environment. Since these renal lesions share identical anatomical backgrounds, their consistently strong AUC scores indicate that the frozen representations capture lesion-specific features rather than merely reflect host organ characteristics.

\subsection{Case Studies}
\label{app_cs}

\begin{figure*}[!h]
    \centering
    \includegraphics[width=0.8\linewidth]{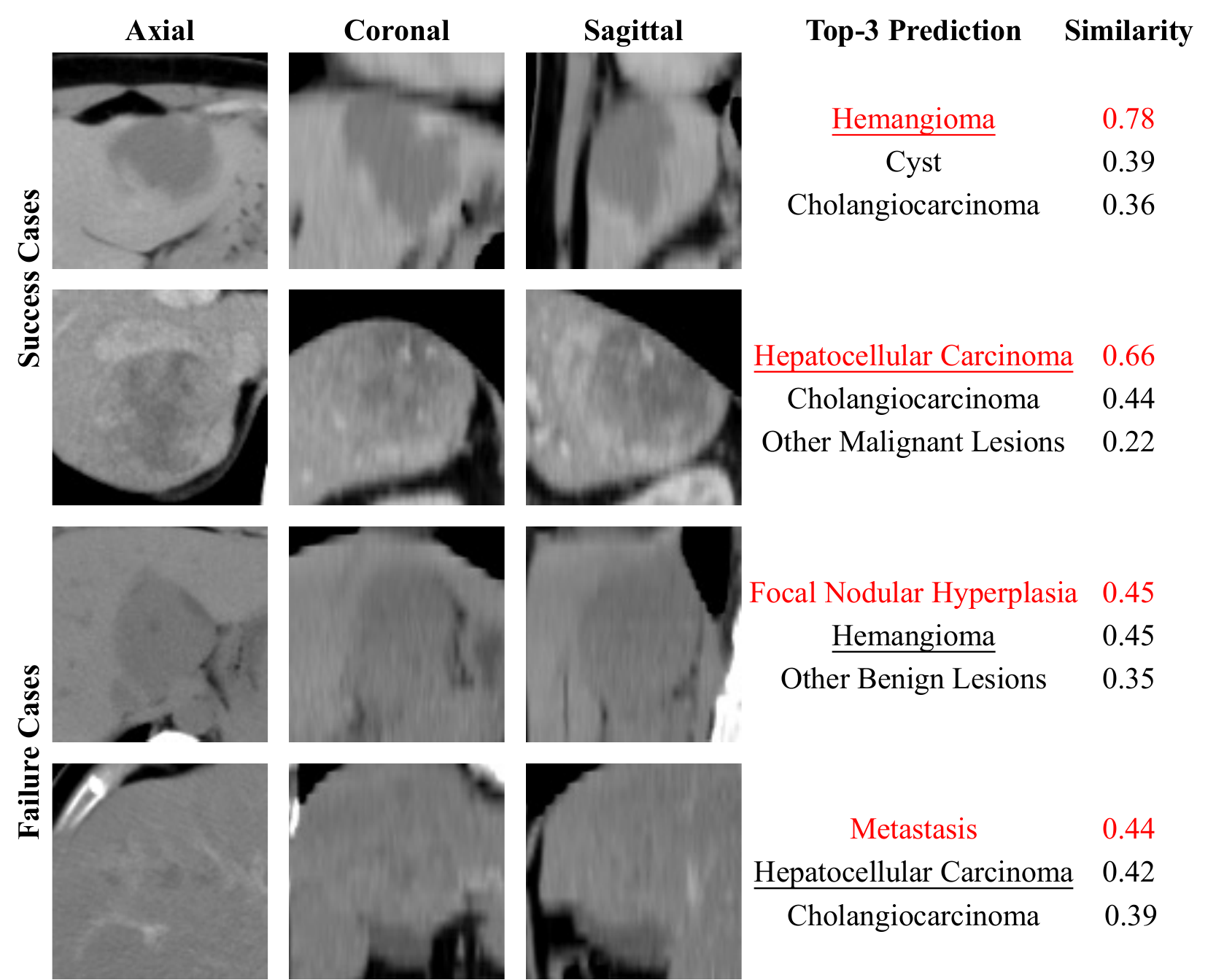}
    \caption{Case studies of Lesion-CLIP for zero-shot lesion classification on the LiLA dataset. The red font indicates the model's top-1 prediction, and the underline represents the ground truth.}
    \label{case}
\end{figure*}

\begin{figure*}[!h]
    \centering
    \includegraphics[width=0.8\linewidth]{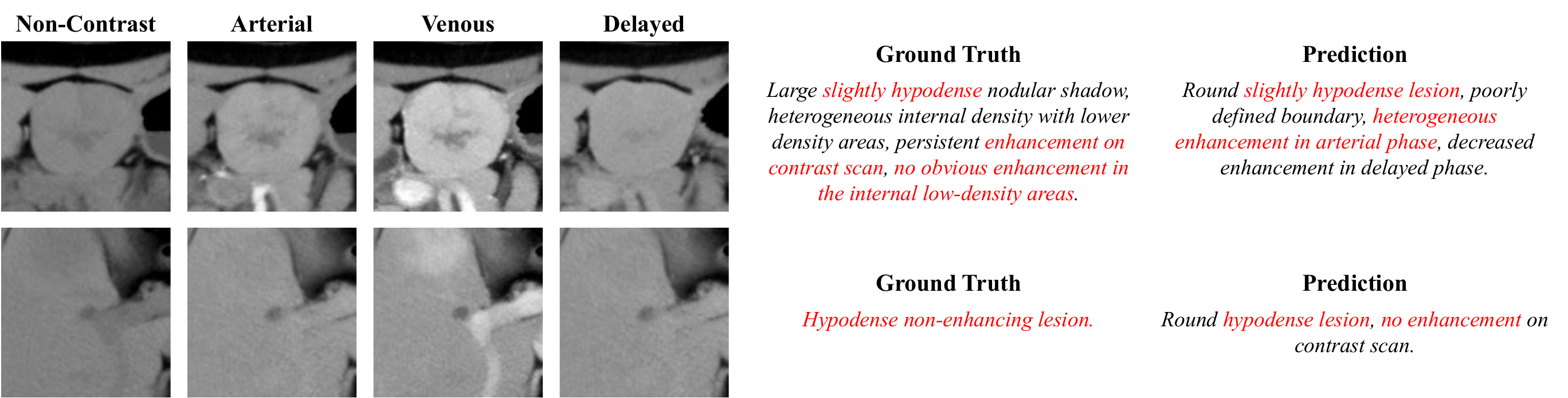}
    \caption{Case studies of Lesion-CLIP for lesion attribute generation on the LiLA dataset. The red font indicates parts where the model's prediction is highly consistent with the ground truth.}
    \label{case2}
\end{figure*}

To qualitatively evaluate Lesion-CLIP, we analyze its clinical efficacy across both discriminative and generative tasks. First, in zero-shot lesion classification presented in Fig.~\ref{case}, our model demonstrates robust similarity-ranking capability. In the illustrated success cases, the ground-truth categories are correctly ranked first with clear similarity margins. Even in the presented failure cases, the true type is still ranked as the runner-up with a marginal similarity gap, and the highly ranked candidates remain clinically plausible and aligned with the ground-truth benign or malignant status. Second, in lesion attribute generation illustrated in Fig.~\ref{case2}, Lesion-CLIP captures and describes multi-phase phenotypic characteristics. As depicted in the representative cases, the model identifies temporal enhancement patterns and translates them into descriptive text, while faithfully reflecting the absence of contrast enhancement on corresponding non-enhancing cases.

\subsection{Subspace Analysis}
\label{app_sa}

\begin{figure*}[!h]
    \centering
    \includegraphics[width=0.9\linewidth]{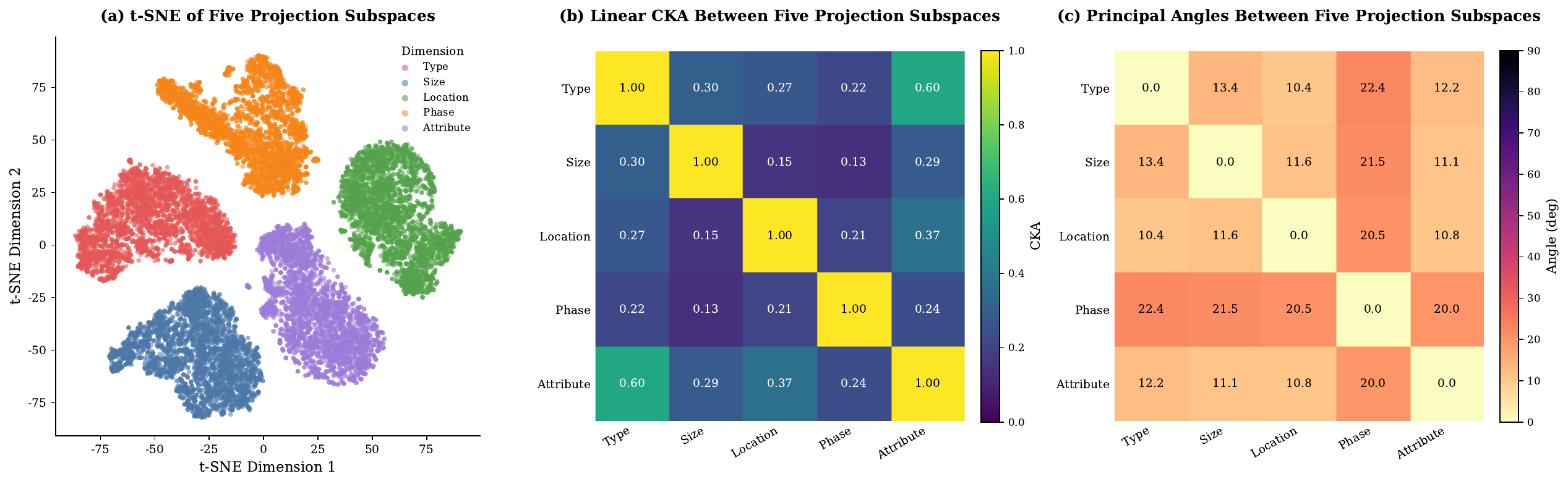}
    \caption{Geometry of the five Lesion-CLIP projection subspaces on the MSWAL dataset.}
    \label{subspace_vis_mswal}
\end{figure*}

To assess the generalizability of our disentangled representations beyond the LiLA domain, we extend the subspace geometry analysis to the external MSWAL dataset. As depicted in Fig.~\ref{subspace_vis_mswal}, the five projection subspaces on MSWAL exhibit topological characteristics remarkably consistent with those observed on LiLA. Specifically, t-SNE visualizations maintain clear inter-dimensional separation. Except for a clinically expected correlation of 0.60 between type and attribute, pairwise linear CKA similarities remain low (mean $<0.3$), suggesting preserved semantic specificity. Furthermore, all principal angles remain consistently above $10^\circ$, preserving the distinct representation manifolds. This cross-dataset geometric stability indicates that Lesion-CLIP captures robust structural priors of multi-dimensional lesion semantics.

\end{document}